\documentclass[11pt]{article}

\usepackage[preprint]{acl}

\usepackage{times}
\usepackage{latexsym}
\usepackage[T1]{fontenc}
\usepackage[utf8]{inputenc}
\usepackage{microtype}
\usepackage{inconsolata}
\usepackage{graphicx}
\usepackage{booktabs}
\usepackage{amsmath,amssymb,amsfonts,amsthm}
\usepackage{bm}
\usepackage{bbm}
\usepackage{multirow}
\usepackage{xcolor}
\usepackage{colortbl}
\usepackage{array}
\usepackage{tabularx}
\usepackage{hyperref}
\usepackage{enumitem}
\usepackage[ruled,vlined]{algorithm2e}
\SetKwInput{KwInput}{Input}
\SetKwInput{KwOutput}{Output}

\newtheorem{theorem}{Theorem}
\newtheorem{proposition}[theorem]{Proposition}
\newtheorem{lemma}{Lemma}

\makeatletter
\renewcommand{\paragraph}{\@startsection{paragraph}{4}{\z@}{0.65ex plus 0.2ex minus .1ex}{-1em}{\normalsize\bfseries}}
\makeatother

\definecolor{oursbg}{RGB}{240,244,249}

\newcommand{\method}{\textsc{Carat}}
\newcommand{\E}{\mathbb{E}}
\newcommand{\Var}{\mathrm{Var}}
\newcommand{\Cov}{\mathrm{Cov}}
\newcommand{\CV}{\mathrm{CV}}
\newcommand{\R}{\mathbb{R}}
\newcommand{\Ind}{\mathbb{I}}
\newcommand{\Beta}{\mathrm{Beta}}
\newcommand{\BB}{\mathrm{BB}}
\newcommand{\cmark}{\checkmark}
\newcommand{\xmark}{$\times$}

\title{\method{}: Contrast-Aware Token-Normalized Rollout Allocation \\ for Efficient Group-Relative Policy Optimization}

\author{
  \textbf{Caleb Nguyen\textsuperscript{1}},
  \textbf{Meilin Chen\textsuperscript{1}},
  \textbf{Nadia Kowalski\textsuperscript{2}},
  \textbf{Arjun Subramanian\textsuperscript{2}}
  \\
  \\
  \textsuperscript{1}University of Bristol \quad
  \textsuperscript{2}ETH Zurich
}

\begin{document}
\maketitle

\begin{abstract}
Group Relative Policy Optimization (GRPO) drives modern reinforcement learning with verifiable rewards (RLVR), yet rollout generation dominates training compute while spending a large share of tokens on zero-gradient groups. Recent prompt selectors and adaptive rollout allocators reduce this waste by targeting non-degenerate prompts, but retain two structural mismatches: they price cost in \emph{rollouts} rather than \emph{generated tokens}---ignoring that failing reasoning traces are often $2\times$--$3\times$ longer than successful ones---and they treat group informativeness as a binary non-degeneracy event rather than a continuous gradient-contrast quantity. We introduce \method{} (\emph{Contrast-Aware Rollout Allocation per Token}), a multi-wave rollout allocator built on within-group effective contrast $C(n,k)=k(n{-}k)/n$. We derive an exact closed-form Beta--Binomial decomposition of the expected marginal contrast gain into aleatoric frontier variance and an imbalance-rescue term, couple it with a concave signal-to-noise utility $U(C)=C/(C{+}\tau)$ and a lightweight dual-head conjugate predictor of outcome probabilities and conditional success/failure lengths, and dispatch variable-size rollout waves by water-filling over marginal utility per expected token. We prove that token-weighted water-filling strictly dominates unit-cost allocators by an exact factor $1{+}\CV_w^2(\sqrt{\ell})$, and introduce a wave-causal baseline that eliminates optional-stopping gradient bias. Across four backbones (1.5B--7B) and six math benchmarks, \method{} surpasses GRPO by $+5.0$ to $+6.1$ average points and outperforms the strongest 2026 baselines (VIGOR, DUET) by $+1.6$ to $+2.1$ points at matched compute while reaching GRPO's accuracy $2.4\times$--$3.0\times$ faster.
\end{abstract}

\section{Introduction}
\label{sec:intro}

Reinforcement learning with verifiable rewards (RLVR) has become the dominant post-training recipe for eliciting multi-step reasoning in large language models~\citep{shao2024deepseekmath,deepseekai2025r1,yu2025dapo}. Group-relative policy optimization (GRPO) removes the critic by sampling a group of $G$ rollouts per prompt, checking binary answer correctness, and normalizing rewards within each group~\citep{shao2024deepseekmath,liu2025drgrpo,zheng2025gspo}. Because reasoning chains span thousands of tokens, autoregressive rollout decoding consumes over $80\%$ of wall-clock training time.

Standard GRPO distributes rollouts uniformly across prompts, wasting compute whenever all $G$ responses receive the same binary reward: unanimous groups produce zero advantage and zero policy gradient. Recent methods mitigate this waste by oversampling and discarding degenerate groups~\citep{yu2025dapo}, filtering prompts via historical pass rates~\citep{zheng2025greso,qu2025difficulty,sun2025difficulty,gao2025curriculum}, or progressively allocating rollouts toward high-variance or high-hit-rate prompts~\citep{nguyen2026vip,wang2026hora,jiang2026vigor,kim2026spend}.

\begin{figure*}[t]
    \centering
    \includegraphics[width=0.98\textwidth]{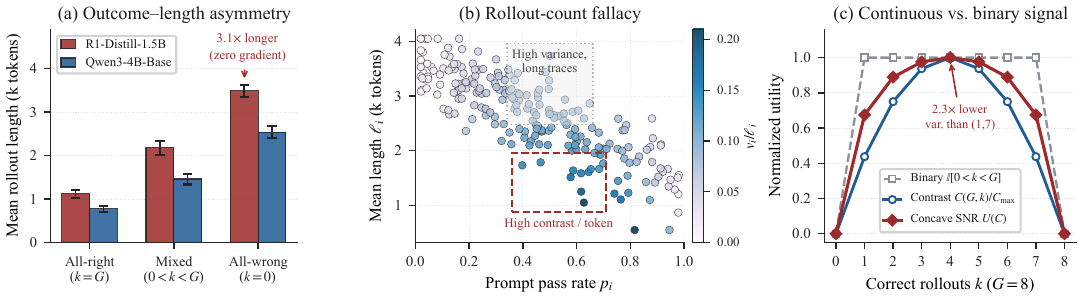}
    \caption{\textbf{Two blind spots in rollout-count allocators.} \textbf{(a)} \emph{Outcome--length asymmetry}: on R1-Distill-1.5B and Qwen3-4B-Base, all-wrong zero-gradient groups average $3.1\times$--$3.3\times$ more tokens per rollout than all-right groups ($L_{\max}{=}4{,}096$). \textbf{(b)} \emph{Rollout-count fallacy}: unit-cost allocators chase high-variance but long prompts (shaded trap), whereas contrast density $v_i/\ell_i$ peaks on moderate-length frontier prompts (dashed box). \textbf{(c)} \emph{Continuous vs.\ binary signal}: at $G{=}8$, binary non-degeneracy equates $(1,7)$ with $(4,4)$, whereas effective contrast $C(G,k)$ and concave SNR utility $U(C)$ reflect the $2.3\times$ lower contrast variance of balanced groups.}
    \label{fig:motivation}
\end{figure*}

Yet existing allocators leave two core inefficiencies unresolved (Figure~\ref{fig:motivation}). First is the \emph{rollout-count fallacy}: almost all schedulers price every rollout as unit cost, even though decoding latency and KV-cache compute scale with \emph{generated tokens}~\citep{liu2026lengthunbiased,gholipour2026tailroll}. In reasoning models, length correlates strongly and negatively with correctness: on \textsc{DeepSeek-R1-Distill-Qwen-1.5B}, all-wrong groups average $3{,}490$ tokens/rollout versus $1{,}120$ for all-right groups (Figure~\ref{fig:motivation}a). Unit-cost pricing therefore funnels budget into long failing prompts that stall batched decoding (Figure~\ref{fig:motivation}b). Second is the \emph{binary non-degeneracy simplification}: scoring a prompt merely by the chance of a mixed outcome ignores both the $2.3\times$ contrast-variance gap between skewed $(1,7)$ and balanced $(4,4)$ groups (Figure~\ref{fig:motivation}c) and the diminishing returns of over-sampling balanced groups.

We introduce \method{} (\emph{Contrast-Aware Rollout Allocation per Token}), a multi-wave allocator that prices rollouts in expected generated tokens and measures learning value via \emph{effective contrast}. For a prompt with $n_i$ rollouts and $k_i$ successes, the within-group reward sum of squares $C(n_i,k_i)=k_i(n_i{-}k_i)/n_i$ vanishes on degenerate groups, equals the harmonic effective sample size of the positive-vs.-negative gradient contrast, and admits an \emph{exact} closed-form Beta--Binomial marginal gain identity (Theorem~\ref{thm:marginal}). Passing $C$ through a strictly concave Bayesian signal-to-noise utility $U(C)=C/(C{+}\tau)$ balances rescuing imbalanced groups against stopping early once a group saturates.

To estimate numerator and denominator online without auxiliary LLMs, \method{} uses a lightweight dual-head conjugate predictor fed by free rollout telemetry---reward, length, truncation, and high-entropy fork statistics~\citep{wang2025beyond8020}. An outcome head outputs prior Beta pseudo-counts updated analytically after each wave, while a conditional length head tracks success and failure lengths $(\hat{\ell}_i^{(1)},\hat{\ell}_i^{(0)})$ separately. At each wave, \method{} dispatches variable batch sizes $m_i^*$ by water-filling over marginal utility per expected token $\rho_i(m)=\Delta U_i(m)/(m\hat{\ell}_i)$, abandoning long hopeless prompts after a $2$-rollout probe and stopping balanced groups early. Finally, a wave-causal split baseline eliminates optional-stopping gradient bias. We summarize our contributions:
\begin{itemize}[leftmargin=*,itemsep=1pt,topsep=1.5pt]
\item We formalize GRPO rollout allocation as maximizing concave effective-contrast SNR utility per generated token, exposing the rollout-count fallacy and binary-signal gap (\S\ref{sec:intro}, \S\ref{sec:method}).
\item We design \method{}, combining a dual-head conjugate outcome--length predictor, multi-wave token-density water-filling, and a wave-causal GRPO baseline with $<1.2$\,ms/wave CPU overhead (\S\ref{sec:method}).
\item We prove four guarantees: an exact sequential Beta--Binomial contrast-gain decomposition, KKT water-filling optimality, an exact efficiency ratio $1{+}\CV_w^2(\sqrt{\ell})$ over unit-cost allocators, and zero optional-stopping bias (\S\ref{sec:theory}).
\item Across four backbones and six math benchmarks (plus science/code transfer in Appendix~\ref{app:extra}), \method{} improves matched-budget accuracy by $+5.0$--$6.1$ points over GRPO and $+1.6$--$2.1$ over DUET, with $2.4\times$--$3.0\times$ wall-clock speedup (\S\ref{sec:experiments}).
\end{itemize}

\section{Related Work}
\label{sec:related}

\paragraph{Group-relative RLVR.}
GRPO~\citep{shao2024deepseekmath} and RLOO~\citep{ahmadian2024rloo} replace critics with group baselines and power modern reasoning models~\citep{deepseekai2025r1,yang2025qwen3}. Recent refinements address clipping and length bias---DAPO~\citep{yu2025dapo}, Dr.GRPO~\citep{liu2025drgrpo}, GSPO~\citep{zheng2025gspo}, VL Norm~\citep{he2025vlnorm}, Length-Unbiased Sequence Policy Optimization~\citep{liu2026lengthunbiased}, Balanced Aggregation~\citep{zeng2026balanced}, and ROAM-GRPO~\citep{duan2026roam}---or evaluate dense token rewards~\citep{singh2026dense}. \method{} acts at the rollout-allocation layer and composes directly with GRPO or Dr.GRPO losses.

\paragraph{Prompt selection and rollout-count allocation.}
Online selectors filter zero-gradient prompts via historical difficulty, dynamics-predictive or small generalizable predictors, graph structure, or prioritized off-policy replay~\citep{zheng2025greso,bae2026odf,qu2025difficulty,sun2025difficulty,gao2025curriculum,zeng2025cures,mao2026dps,qu2026gps,baroian2026replay,wu2026movingedge,li2026unified,mao2026popo,liang2026leeps,liu2026graphsched}. Adaptive allocators further vary rollout counts across prompts---and, in multi-turn agentic settings, across turn-level prefixes~\citep{zou2026trace,tran2026measure}: GVM~\citep{yao2025gvm} and VIP~\citep{nguyen2026vip} minimize predicted gradient variance, Knapsack RL~\citep{li2025knapsack} casts heterogeneous budgeting as knapsack optimization, HORA~\citep{wang2026hora} maximizes hit utility, XRPO~\citep{bamba2025xrpo} blends uncertainty reduction with UCB bonuses, VIGOR~\citep{jiang2026vigor} and~\citet{kim2026spend} expand high-variance prompts, CERO~\citep{zong2026cero} paces admission over rounds, FastRL~\citep{yang2026fastrl} adapts scale via advantage pruning, and~\citet{fang2026allocate} and SERA~\citep{chen2026sera} pair dynamic allocation with advantage or scale modulation. All price rollouts uniformly rather than by conditional token cost and optimize binary non-degeneracy, hit probability, or linear variance rather than concave contrast per token.

\paragraph{Token-level efficiency and entropy signals.}
High-entropy minority tokens mark reasoning forks driving RLVR~\citep{wang2025beyond8020,zhuang2025multitemp}, while response-length tails dominate serving latency~\citep{gholipour2026tailroll}. Orthogonal token-budget methods abort rollouts mid-generation via auxiliary quality heads (ARRoL~\citep{xu2026arrol}) or marker gates (DUET~\citep{hu2026duet}), or subsample backward-pass tokens via Horvitz--Thompson reweighting (NAT~\citep{sang2026nat}). \method{} preserves complete on-policy generations without truncation bias while normalizing multi-wave allocation by conditional token length.

\section{Preliminaries}
\label{sec:prelim}

Given prompt pool $\mathcal{P}=\{x_1,\dots,x_M\}$ and policy $\pi_\theta$, GRPO samples $G$ i.i.d.\ trajectories $\{y_{i,j}\}_{j=1}^G\sim\pi_{\theta_{\mathrm{old}}}(\cdot\mid x_i)$ of lengths $\ell_{i,j}\le L_{\max}$, obtains binary rewards $r_{i,j}\in\{0,1\}$ with pass probability $p_i=\E[r_{i,j}]$, and maximizes
\begin{equation}
\mathcal{J}_{\mathrm{GRPO}}(\theta)=\frac{1}{|\mathcal{B}|}\sum_{i\in\mathcal{B}}\frac{1}{G}\sum_{j=1}^G \mathcal{L}_{\mathrm{clip}}\!\big(\rho_{i,j}(\theta),\hat{A}_{i,j}\big),
\label{eq:grpo}
\end{equation}
where $\hat{A}_{i,j}=(r_{i,j}-\bar{r}_i)/(\sigma_i+\epsilon)$ with group mean $\bar{r}_i$ and std $\sigma_i=\sqrt{\bar{r}_i(1{-}\bar{r}_i)}$ (or unstandardized $r_{i,j}{-}\bar{r}_i$ in Dr.GRPO~\citep{liu2025drgrpo}). Writing $s_{i,j}=\nabla_\theta\log\pi_\theta(y_{i,j}\mid x_i)$, the exact on-policy gradient satisfies
\begin{equation}
\nabla_\theta J(\pi_\theta;x_i)=\E[r_{i,j}s_{i,j}]=p_i(1{-}p_i)\big(\mu_i^+ - \mu_i^-\big),
\label{eq:grad-contrast}
\end{equation}
where $\mu_i^\pm=\E[s_{i,j}\mid r_{i,j}\in\{1,0\}]$. For $n_i$ rollouts with $k_i$ successes, estimating $\delta_i=\mu_i^+{-}\mu_i^-$ via $\hat{\delta}_i=\bar{s}_i^+{-}\bar{s}_i^-$ incurs variance $\Var(\hat{\delta}_i\mid k_i,n_i)\approx\sigma_\epsilon^2(\frac{1}{k_i}+\frac{1}{n_i-k_i})=\sigma_\epsilon^2/C(n_i,k_i)$, defining the \emph{effective contrast}
\begin{equation}
C(n_i,k_i)\;\equiv\;\sum_{j=1}^{n_i}(r_{i,j}-\bar{r}_i)^2\;=\;\frac{k_i(n_i-k_i)}{n_i}.
\label{eq:contrast}
\end{equation}
When $k_i\in\{0,n_i\}$, $C{=}0$; at $n_i{=}8$, balanced $(4,4)$ gives $C{=}2.0$ vs.\ $C{=}0.875$ for skewed $(1,7)$.

\section{\method{}}
\label{sec:method}

\begin{figure*}[t]
    \centering
    \includegraphics[width=0.98\textwidth]{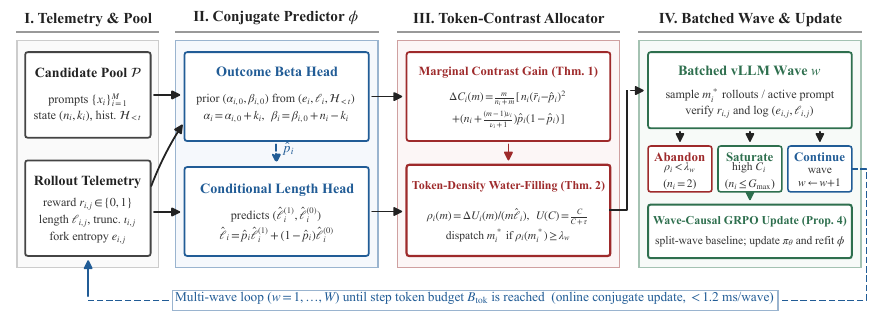}
    \caption{\textbf{\method{} architecture.} Across $W$ batched waves per RL step, free rollout telemetry $(r_{i,j},\ell_{i,j},e_{i,j})$ feeds a dual-head conjugate predictor maintaining a Beta outcome posterior and conditional success/failure length estimates. \method{} evaluates exact marginal contrast gain (Theorem~\ref{thm:marginal}), scores concave SNR utility per expected token, and dispatches variable wave sizes $m_i^*$ via water-filling (Theorem~\ref{thm:waterfill}). Unpromising prompts are abandoned early, balanced prompts saturate early, and retained groups update $\pi_\theta$ with a zero-bias wave-causal GRPO baseline (Proposition~\ref{prop:unbiased}).}
    \label{fig:architecture}
\end{figure*}

\method{} executes rollout generation across $W$ batched waves per optimizer step (Figure~\ref{fig:architecture}), dynamically assigning $n_i\in\{0\}\cup[2,G_{\max}]$ rollouts to maximize total concave contrast utility within a step token budget $B_{\mathrm{tok}}$.

\subsection{Effective Contrast and Concave SNR Utility}
\label{sec:method-utility}

Maximizing raw $\sum_i C(n_i,k_i)$ would dump all tokens onto one short frontier prompt. Modeling the true contrast $\delta_i$ with prior scale $\sigma_0^2$ and conditional estimation variance $\sigma_\epsilon^2/C(n_i,k_i)$ yields the empirical-Bayes fractional variance reduction (signal-to-noise utility) with scale $\tau=\sigma_\epsilon^2/\sigma_0^2>0$:
\begin{equation}
U\!\big(C(n_i,k_i)\big)\;=\;\frac{C(n_i,k_i)}{C(n_i,k_i)+\tau}\;\in\;[0,1).
\label{eq:utility}
\end{equation}
$U(\cdot)$ vanishes on degenerate groups ($U(0){=}0$), is strictly increasing and strictly concave (favoring initial contrast $0\to 1$ while saturating balanced groups $C\ge 2$), and has residual risk $1{-}U(C)=\tau/(C{+}\tau)$ proportional to gradient MSE. Given posterior $(\alpha_i,\beta_i)$ after $(n_i,k_i)$ rollouts, the expected marginal utility of $m\ge 1$ additional rollouts is
\begin{align}
\Delta U_i(m) &= \E_{S\sim\BB_i(m)}\!\big[U\big(C(n_i{+}m,k_i{+}S)\big)\big] \nonumber\\
&\quad -\,U\big(C(n_i,k_i)\big),
\label{eq:delta-u}
\end{align}
where $\BB_i(m)\equiv\BB(m,\alpha_i,\beta_i)$ is the Beta--Binomial predictive distribution, evaluated exactly in microseconds over $m{+}1\le 17$ terms and driven to first order by Theorem~\ref{thm:marginal}.

\subsection{Dual-Head Conjugate Outcome--Length Predictor}
\label{sec:method-pred}

Each rollout $y_{i,j}$ provides three free signals from the serving engine: reward $r_{i,j}\in\{0,1\}$, token length $\ell_{i,j}$ (with truncation flag $\iota_{i,j}=\Ind[\ell_{i,j}{=}L_{\max}]$), and fork-entropy statistics $e_{i,j}=(H^{\mathrm{top}\text{-}20\%}_{i,j},H^{\mathrm{mean}}_{i,j})$~\citep{wang2025beyond8020}. High fork entropy on a correct trace indicates a fragile boundary problem ($p_i\approx 0.5$), whereas low fork entropy on an incorrect trace indicates confident failure ($p_i\approx 0$). Prompt features $\bm{z}_i\in\R^{18}$---combining exponentially decayed summaries from the past $H_{\mathrm{win}}{=}5$ visits with current-step telemetry---feed a $32$-unit two-layer MLP $\phi$ with two heads:

\paragraph{Outcome Beta head (analytical conjugate update).}
The outcome head predicts \emph{prior} pseudo-counts $(\alpha_{i,0},\beta_{i,0})=\big(\sigma(\ell_{\mu,i})\nu_{i,0},(1{-}\sigma(\ell_{\mu,i}))\nu_{i,0}\big)$ ($\nu_{i,0}=\mathrm{softplus}(\ell_{\nu,i}){+}\nu_{\min}$), which current-step verified outcomes $(n_i,k_i)$ update analytically:
\begin{equation}
\alpha_i = \alpha_{i,0} + k_i,\qquad \beta_i = \beta_{i,0} + (n_i - k_i),
\label{eq:conjugate}
\end{equation}
yielding posterior mean $\hat{p}_i=\alpha_i/(\alpha_i+\beta_i)$ and monotonically growing concentration $\nu_i=\nu_{i,0}+n_i$.

\paragraph{Conditional length head.}
To capture outcome--length asymmetry, the second head predicts conditional log-lengths $(\log\tilde{\ell}_i^{(1)},\log\tilde{\ell}_i^{(0)})$, shrunk toward observed current-step lengths with conjugate weight $\gamma_\ell{=}2$:
\begin{equation}
\log\hat{\ell}_i^{(c)}=\frac{\gamma_\ell\log\tilde{\ell}_i^{(c)}+\sum_{j:r_{i,j}=c}\log\ell_{i,j}}{\gamma_\ell + n_i^{(c)}},
\label{eq:cond-len}
\end{equation}
for $c\in\{0,1\}$, giving expected next-rollout token cost
\begin{equation}
\hat{\ell}_i\;=\;\hat{p}_i\,\hat{\ell}_i^{(1)} + (1-\hat{p}_i)\,\hat{\ell}_i^{(0)}.
\label{eq:exp-len}
\end{equation}
After each RL step, $\phi$ is refitted on CPU in $<45$\,ms via Beta--Binomial NLL plus Huber log-length loss over the past five steps (Appendix~\ref{app:setup}).

\subsection{Multi-Wave Water-Filling and Wave-Causal Update}
\label{sec:method-dispatch}

\begin{algorithm}[t]
\footnotesize
\DontPrintSemicolon
\SetAlgoLined
\caption{\method{} multi-wave rollout allocation}
\label{alg:carat}
\KwInput{Pool $\mathcal{P}$; token budget $B_{\mathrm{tok}}$; waves $W$; $G_{\max}$; $\tau$; predictor $\phi$}
\KwOutput{Non-degenerate groups $\mathcal{B}_{\mathrm{eff}}$ for policy update}
\BlankLine
Initialize $n_i\leftarrow 0$, $k_i\leftarrow 0$ ($\forall i\in\mathcal{P}$); $T_{\mathrm{used}}\leftarrow 0$\;
\For{$w = 1, \dots, W$}{
  $b_w \leftarrow (B_{\mathrm{tok}} - T_{\mathrm{used}})/(W - w + 1)$\;
  \ForEach{active $i\in\mathcal{P}$ with $n_i < G_{\max}$}{
    Update $(\alpha_i,\beta_i)$ via \eqref{eq:conjugate} and $\hat{\ell}_i$ via \eqref{eq:exp-len}\;
    $m_{\min}\leftarrow 2$ if $n_i{=}0$ else $1$\;
    $m_i^* \leftarrow \arg\max_{m_{\min}\le m \le G_{\max}-n_i} \rho_i(m)$ via \eqref{eq:density}\;
  }
  Sort by descending $\rho_i(m_i^*)$; take largest prefix $\mathcal{S}_w$ with $\sum_{i\in\mathcal{S}_w} m_i^*\hat{\ell}_i \le b_w$ and $\rho_i(m_i^*)\ge \lambda_{\mathrm{floor}}$\;
  Generate $m_i^*$ rollouts per $i\in\mathcal{S}_w$ via batched vLLM\;
  Verify $r_{i,j}$, log $(e_{i,j},\ell_{i,j})$, update $(n_i,k_i)$ and $T_{\mathrm{used}}$\;
  \If{$T_{\mathrm{used}} \ge B_{\mathrm{tok}}$}{\textbf{break}}
}
$\mathcal{B}_{\mathrm{eff}}\leftarrow \{i\in\mathcal{P}: 0 < k_i < n_i\}$\;
Compute wave-causal advantages \eqref{eq:causal-adv}; update $\pi_\theta$, refit $\phi$\;
\Return $\mathcal{B}_{\mathrm{eff}}$\;
\end{algorithm}

At wave $w\in\{1,\dots,W\}$, \method{} scores every active prompt by \emph{marginal contrast-SNR density per expected token}:
\begin{equation}
\rho_i(m)\;=\;\frac{\Delta U_i(m)}{m\,\hat{\ell}_i},
\label{eq:density}
\end{equation}
and selects $m_i^*=\arg\max_m\rho_i(m)$ ($m\ge 2$ when $n_i{=}0$, since $C(1,S)\equiv 0$; on epoch~1 without history, Wave~1 probes $2B$ prompts with $2$ rollouts each). Selecting the highest-density prefix filling wave budget $b_w$ (Algorithm~\ref{alg:carat}) unifies three behaviors without ad-hoc thresholds: \emph{early abandonment} (long unanimous low-entropy probes drop below cutoff at $n_i{=}2$), \emph{imbalance rescue} (high-entropy unanimous probes retain moderate $\hat{p}_i$ and gain priority via $(\bar{r}_i{-}\hat{p}_i)^2$), and \emph{dynamic saturation} (balanced groups stop early via concavity of $U$).

\paragraph{Wave-causal GRPO baseline.}
Because adaptive stopping couples group size $N_i$ with observed rewards, full-group centering $\bar{r}_i$ introduces small optional-stopping bias. For rollout $j$ generated in wave $w$ of prompt $i$, we instead use the \emph{wave-causal baseline}
\begin{equation}
b_{i,w}^{\mathrm{causal}} =
\begin{cases}
\frac{1}{m_{i,1}-1}\sum_{j'\in\mathcal{W}_{i,1}\setminus\{j\}} r_{i,j'}, & w = 1, \\[3pt]
\frac{1}{n_{i,<w}}\sum_{u < w}\sum_{j'\in\mathcal{W}_{i,u}} r_{i,j'}, & w \ge 2,
\end{cases}
\label{eq:causal-adv}
\end{equation}
with equal per-prompt loss weight $1/|\mathcal{B}_{\mathrm{eff}}|$ (preventing short prompts with larger $N_i$ from dominating updates) and smoothed scale $\tilde{\sigma}_i=\sqrt{\hat{p}_i(1{-}\hat{p}_i)}+\epsilon$.

\section{Theoretical Analysis}
\label{sec:theory}

Full proofs of Theorems~\ref{thm:marginal}--\ref{thm:asymmetry} and Proposition~\ref{prop:unbiased} appear in Appendix~\ref{app:proofs}.

\begin{theorem}[Exact sequential contrast-gain decomposition]
\label{thm:marginal}
Given $n_i\ge 0$ observed rollouts with $k_i$ successes ($\bar{r}_i=k_i/n_i$ for $n_i\ge 1$) and Beta posterior $\Beta(\alpha_i,\beta_i)$ ($\hat{p}_i=\alpha_i/\nu_i$, $\nu_i=\alpha_i+\beta_i>0$), drawing $m\ge 1$ additional rollouts with $S\sim\BB(m,\alpha_i,\beta_i)$ yields the exact expected gain in effective contrast:
\begin{multline}
\Delta C_i(n_i,k_i,m)=\frac{m}{n_i{+}m}\bigg[n_i(\bar{r}_i{-}\hat{p}_i)^2 \\
+\left(n_i+\frac{(m{-}1)\nu_i}{\nu_i{+}1}\right)\hat{p}_i(1{-}\hat{p}_i)\bigg].
\label{eq:thm-contrast}
\end{multline}
In particular: (i) for $m{=}1, n_i\ge 1$, $\Delta C_i=\frac{n_i}{n_i+1}[\hat{p}_i(1{-}\hat{p}_i)+(\bar{r}_i{-}\hat{p}_i)^2]$ decomposes into aleatoric frontier variance plus an imbalance-rescue term; (ii) for cold-start prompts ($n_i{=}0$), $\Delta C_i=(m{-}1)\frac{\nu_i}{\nu_i+1}\hat{p}_i(1{-}\hat{p}_i)$, automatically discounting epistemic uncertainty.
\end{theorem}

\begin{theorem}[Token-weighted water-filling optimality]
\label{thm:waterfill}
Let $\tilde{v}_i=\frac{\nu_i}{\nu_i+1}\hat{p}_i(1{-}\hat{p}_i)>0$ and $\hat{\ell}_i>0$. The continuous relaxation maximizing $\sum_{i=1}^M U((n_i{-}1)\tilde{v}_i)$ over $n_i\in[1,G_{\max}]$ (or $n_i{=}0$) subject to $\sum_i n_i\hat{\ell}_i\le B_{\mathrm{tok}}$ has unique KKT optimum parameterized by dual token price $\lambda^*>0$:
\begin{equation}
n_i^* = \mathrm{clip}_{[0,G_{\max}]}\!\bigg(1{+}\sqrt{\tfrac{\tau}{\lambda^*\hat{\ell}_i\tilde{v}_i}}{-}\tfrac{\tau}{\tilde{v}_i}\bigg)\Ind\!\big[\tfrac{\tilde{v}_i}{\hat{\ell}_i}{>}\lambda^*\tau\big].
\label{eq:waterfill}
\end{equation}
Allocations thus scale as $\hat{\ell}_i^{-1/2}$ and prune prompts with $\tilde{v}_i/\hat{\ell}_i\le\lambda^*\tau$. By concavity of $U$, greedy token-density dispatch achieves total utility within an additive gap of at most $\max_i U(C_i(G_{\max}))$ of the integer optimum.
\end{theorem}

\begin{theorem}[Exact token-asymmetry efficiency gain]
\label{thm:asymmetry}
For $M$ active interior prompts with expected contrast $C_i(n_i)=n_i\tilde{v}_i$ and residual estimation risk $R(\bm{n})=\sum_{i=1}^M \frac{\tau}{n_i\tilde{v}_i+\tau}$, comparing token-optimal risk $R_{\mathrm{tok}}^*$ against unit-cost optimal risk $R_{\mathrm{unit}}^*$ (ignoring $\hat{\ell}_i$) rescaled to the identical effective token budget $\widetilde{B}=B_{\mathrm{tok}}+\tau\sum_i \hat{\ell}_i/\tilde{v}_i$ yields the exact identity
\begin{equation}
\frac{R_{\mathrm{unit}}^*}{R_{\mathrm{tok}}^*}\;=\;1 + \CV_w^2\!\big(\sqrt{\hat{\ell}}\big)\;\ge\;1,
\label{eq:cv-gain}
\end{equation}
where $\CV_w(\sqrt{\hat{\ell}})$ is the coefficient of variation under weights $w_i\propto \tilde{v}_i^{-1/2}$, with equality iff all $\hat{\ell}_i$ are identical.
\end{theorem}

Because $w_i\propto\tilde{v}_i^{-1/2}$ places heavier weight on low-variance prompts (long failing vs.\ short easy), outcome--length asymmetry amplifies $\CV_w^2(\sqrt{\hat{\ell}})$ and widens \method{}'s advantage at longer cutoffs $L_{\max}$.

\begin{proposition}[Unbiased wave-causal gradient and cost]
\label{prop:unbiased}
For any wave-adapted stopping time $N_i=\sum_{w=1}^{W_i} m_{i,w}\le G_{\max}$ determined by telemetry up to wave $w{-}1$, under conditionally i.i.d.\ on-policy rollouts within each wave, the unclipped wave-causal estimator $\hat{g}_i^{\mathrm{causal}}=\sum_{w=1}^{W_i}\sum_{j\in\mathcal{W}_{i,w}}(r_{i,j}-b_{i,w}^{\mathrm{causal}})s_{i,j}$ satisfies $\E[\hat{g}_i^{\mathrm{causal}}]=\E[N_i]\nabla_\theta J(\pi_\theta;x_i)$ exactly, whereas full-group centering incurs bias $\mathcal{O}(\Var(N_i)/\E[N_i]^2)$. Per-wave prediction and sorting cost $\mathcal{O}(M(d_f{+}G_{\max}{+}\log M))$ ($<1.2$\,ms CPU).
\end{proposition}

\begin{table*}[t]
\centering
\scriptsize
\renewcommand{\arraystretch}{0.95}
\setlength{\tabcolsep}{3.4pt}
\begin{tabular}{l cccccc c cc}
\toprule
\textbf{Method} & \textbf{MATH500} & \textbf{AIME24} & \textbf{AIME25} & \textbf{AMC23} & \textbf{Minerva} & \textbf{Olympiad} & \textbf{Avg.} & \textbf{Non-deg.\,\%} & \textbf{Ctr./1M} \\
\midrule
\multicolumn{10}{c}{\textit{\textbf{Qwen2.5-Math-1.5B}} (matched wall-clock budget: 2.8\,h on $4{\times}$H100)}\\
\midrule
GRPO~\citep{shao2024deepseekmath} & 71.4 & 13.3 & 10.0 & 47.5 & 27.6 & 35.4 & 34.20 & 49.4 & 48.2 \\
DAPO (DS)~\citep{yu2025dapo}       & 72.6 & 15.0 & 11.7 & 50.0 & 28.3 & 36.6 & 35.70 & 56.1 & 54.6 \\
GRESO~\citep{zheng2025greso}       & 72.8 & 15.0 & 11.7 & 50.6 & 28.7 & 36.8 & 35.93 & 68.4 & 61.8 \\
HORA~\citep{wang2026hora}          & 73.2 & 15.8 & 12.5 & 51.3 & 29.0 & 37.1 & 36.48 & 71.2 & 66.4 \\
VIGOR~\citep{jiang2026vigor}       & 73.8 & 16.7 & 12.5 & 51.9 & 29.4 & 37.7 & 37.00 & 74.8 & 72.5 \\
DUET~\citep{hu2026duet}            & 74.4 & 17.5 & 13.3 & 52.5 & 29.8 & 38.2 & 37.62 & 78.6 & 84.1 \\
\rowcolor{oursbg}
\textbf{\method{} (ours)}          & \textbf{75.8} & \textbf{19.2} & \textbf{15.0} & \textbf{54.4} & \textbf{31.2} & \textbf{39.6} & \textbf{39.20} & \textbf{88.4} & \textbf{114.6} \\
\midrule
\multicolumn{10}{c}{\textit{\textbf{DeepSeek-R1-Distill-Qwen-1.5B}} (matched wall-clock budget: 6.0\,h on $4{\times}$H100)}\\
\midrule
GRPO                               & 79.2 & 24.2 & 18.3 & 56.3 & 29.8 & 41.2 & 41.50 & 46.8 & 42.1 \\
DAPO (DS)                          & 80.4 & 25.8 & 20.0 & 58.1 & 30.5 & 42.5 & 42.88 & 53.9 & 49.4 \\
GRESO                              & 80.8 & 26.7 & 20.0 & 58.8 & 30.9 & 43.0 & 43.37 & 66.2 & 57.6 \\
HORA                               & 81.2 & 27.5 & 20.8 & 59.4 & 31.3 & 43.4 & 43.93 & 69.8 & 63.2 \\
VIGOR                              & 81.8 & 28.3 & 21.7 & 60.6 & 31.6 & 44.1 & 44.68 & 73.5 & 70.4 \\
DUET                               & 82.6 & 29.2 & 22.5 & 61.9 & 32.0 & 45.0 & 45.53 & 77.9 & 80.8 \\
\rowcolor{oursbg}
\textbf{\method{} (ours)}          & \textbf{84.2} & \textbf{31.7} & \textbf{25.0} & \textbf{64.4} & \textbf{33.5} & \textbf{46.8} & \textbf{47.60} & \textbf{87.8} & \textbf{107.2} \\
\midrule
\multicolumn{10}{c}{\textit{\textbf{Qwen3-4B-Base}} (matched wall-clock budget: 5.6\,h on $4{\times}$H100)}\\
\midrule
GRPO                               & 82.4 & 21.7 & 17.5 & 57.5 & 39.7 & 47.4 & 44.37 & 51.2 & 46.5 \\
DAPO (DS)                          & 83.6 & 23.3 & 19.2 & 59.4 & 40.4 & 48.6 & 45.75 & 58.0 & 53.8 \\
GRESO                              & 83.8 & 24.2 & 19.2 & 60.0 & 40.8 & 49.0 & 46.17 & 70.4 & 61.2 \\
HORA                               & 84.2 & 25.0 & 20.0 & 60.6 & 41.2 & 49.5 & 46.75 & 73.1 & 66.9 \\
VIGOR                              & 84.8 & 25.8 & 20.8 & 61.9 & 41.5 & 50.2 & 47.50 & 76.2 & 73.4 \\
DUET                               & 85.4 & 26.7 & 21.7 & 62.5 & 41.9 & 50.8 & 48.17 & 80.1 & 85.6 \\
\rowcolor{oursbg}
\textbf{\method{} (ours)}          & \textbf{86.8} & \textbf{29.2} & \textbf{24.2} & \textbf{65.0} & \textbf{43.4} & \textbf{52.6} & \textbf{50.20} & \textbf{89.5} & \textbf{116.4} \\
\midrule
\multicolumn{10}{c}{\textit{\textbf{Qwen2.5-Math-7B}} (matched wall-clock budget: 8.4\,h on $4{\times}$H100)}\\
\midrule
GRPO                               & 79.6 & 28.3 & 21.7 & 62.5 & 34.2 & 42.8 & 44.85 & 48.5 & 45.1 \\
DAPO (DS)                          & 80.8 & 30.0 & 23.3 & 64.4 & 34.9 & 43.9 & 46.22 & 55.4 & 52.0 \\
GRESO                              & 81.0 & 30.8 & 23.3 & 65.0 & 35.3 & 44.3 & 46.62 & 68.1 & 59.8 \\
HORA                               & 81.4 & 31.7 & 24.2 & 65.6 & 35.7 & 44.8 & 47.23 & 71.0 & 65.3 \\
VIGOR                              & 82.0 & 32.5 & 25.0 & 66.9 & 36.0 & 45.4 & 47.97 & 74.4 & 71.9 \\
DUET                               & 82.6 & 33.3 & 25.8 & 67.5 & 36.4 & 46.0 & 48.60 & 78.8 & 83.2 \\
\rowcolor{oursbg}
\textbf{\method{} (ours)}          & \textbf{84.0} & \textbf{35.8} & \textbf{28.3} & \textbf{70.0} & \textbf{37.9} & \textbf{47.7} & \textbf{50.62} & \textbf{88.9} & \textbf{112.8} \\
\bottomrule
\end{tabular}
\caption{\textbf{Matched wall-clock mathematical reasoning accuracy (\%)} across six benchmarks and four backbones ($L_{\max}{=}4{,}096$, $B{=}128$). \textbf{Non-deg.\,\%}: fraction of completed groups with mixed rewards; \textbf{Ctr./1M}: harvested effective contrast $\sum C(n_i,k_i)$ per million generated tokens. \method{} leads every benchmark and backbone at $2.4\times$--$2.5\times$ GRPO's contrast yield per token. Best in \textbf{bold}.}
\label{tab:main}
\end{table*}

\section{Experiments}
\label{sec:experiments}

\subsection{Setup}
\label{sec:setup}

We train on the combined $25{,}417$ verifiable problems from DAPO-Math-17K~\citep{yu2025dapo} and MATH-train~\citep{hendrycks2021math}, and evaluate on six math benchmarks---\textsc{MATH500}~\citep{lightman2024verify}, \textsc{AIME24}, \textsc{AIME25}, \textsc{AMC23}, \textsc{MinervaMath}~\citep{lewkowycz2022minerva}, and \textsc{OlympiadBench}~\citep{he2024olympiadbench}---reporting exact-match accuracy (avg@16 on AIME/AMC, avg@4 elsewhere) and unweighted average. Out-of-domain transfer to \textsc{GPQA-Diamond}~\citep{rein2023gpqa} and \textsc{LiveCodeBench}~\citep{jain2024livecodebench} is in Appendix~\ref{app:extra}. Our main suite covers \textsc{Qwen2.5-Math-1.5B}~\citep{yang2024qwen25math}, \textsc{DeepSeek-R1-Distill-Qwen-1.5B}~\citep{deepseekai2025r1}, \textsc{Qwen3-4B-Base}~\citep{yang2025qwen3}, and \textsc{Qwen2.5-Math-7B} (plus \textsc{Qwen3-1.7B/8B} for scaling), comparing against \textbf{GRPO} ($G{=}8$), \textbf{DAPO (DS)}, \textbf{GRESO}, \textbf{HORA}, \textbf{VIGOR}, and \textbf{DUET}. All runs execute on $4{\times}$H100 80GB (FSDP + vLLM), $B{=}128$, $L_{\max}{=}4{,}096$, $\text{lr}{=}10^{-6}$, $\epsilon_{\mathrm{clip}}{=}0.2$, $\beta_{\mathrm{KL}}{=}0$; \method{} uses $W{=}4, G_{\max}{=}16, \tau{=}1.2, \gamma_\ell{=}2, H_{\mathrm{win}}{=}5$ across three seeds (details in Appendix~\ref{app:setup}).

\subsection{Main Results}
\label{sec:main}

Table~\ref{tab:main} compares all methods under identical wall-clock budgets per backbone (matching $150$ uniform GRPO steps). \method{} leads every benchmark on all four backbones, improving 6-benchmark average over GRPO by $+5.00$ on Qwen2.5-Math-1.5B ($39.20$ vs.\ $34.20$), $+6.10$ on R1-Distill-1.5B ($47.60$ vs.\ $41.50$), $+5.83$ on Qwen3-4B-Base ($50.20$ vs.\ $44.37$), and $+5.77$ on Qwen2.5-Math-7B ($50.62$ vs.\ $44.85$). Unit-cost allocators (GRESO, HORA, VIGOR) trail by $+2.20$--$2.92$ points because they spend long rollouts on hard failing prompts. \method{} also outperforms DUET---the strongest 2026 token-budget baseline---by $+1.58$--$2.07$ average points ($+2.5$ on AIME24/25 for R1-Distill and Qwen3-4B), reflecting cleaner updates without mid-generation truncation. These gains track contrast density: \method{} lifts harvested contrast to $107.2$--$116.4$ per 1M tokens ($2.4\times$--$2.5\times$ GRPO, $1.32\times$--$1.36\times$ DUET) and non-degenerate yield to $87.8\%$--$89.5\%$. Large-batch ($B{=}256$) and $G{=}16$ runs (Appendix~\ref{app:extra}) confirm matching asymptotic gains.

\subsection{Ablation Study}
\label{sec:ablation}

\begin{table}[t]
\centering
\scriptsize
\setlength{\tabcolsep}{2.6pt}
\begin{tabular}{l ccc}
\toprule
\textbf{Variant} & \textbf{R1-1.5B} & \textbf{Q3-4B} & \textbf{Ctr./1M} \\
\midrule
\rowcolor{oursbg}
\textbf{\method{} (full)} & \textbf{47.60} & \textbf{50.20} & \textbf{116.4} \\
\midrule
w/o Token norm.\ ($\hat{\ell}_i{\equiv}1$) & 45.42 & 48.12 & 81.8 \\
w/o Concave SNR $U(C)$ (linear $C$) & 45.88 & 48.54 & 96.2 \\
w/o Contrast metric (binary non-deg.) & 46.05 & 48.68 & 89.4 \\
w/o Fork-entropy features & 46.24 & 48.91 & 95.1 \\
w/o Cond.\ length ($\hat{\ell}^{(1)}{=}\hat{\ell}^{(0)}$) & 46.58 & 49.25 & 101.3 \\
Fixed group size ($n_i\in\{0,8\}$) & 46.32 & 49.04 & 93.7 \\
w/o Wave-causal baseline (full $\bar{r}_i$) & 47.18 & 49.82 & 115.8 \\
\bottomrule
\end{tabular}
\caption{\textbf{Component ablations} on R1-Distill-1.5B and Qwen3-4B-Base (avg.\ \%, Qwen3-4B contrast/1M). Token normalization and concave contrast utility drive the largest gains.}
\label{tab:ablation}
\end{table}

Table~\ref{tab:ablation} isolates each component. Removing \emph{token normalization} ($\hat{\ell}_i{\equiv}1$) causes the largest drop ($-2.18$/$-2.08$ points) and slashes contrast density ($116.4{\to}81.8$), validating Theorem~\ref{thm:asymmetry}. Replacing \emph{concave SNR} $U(C)$ with linear $C$ costs $-1.72$/$-1.66$ by over-concentrating budget on a few short prompts. Reverting to \emph{binary non-degeneracy} drops $-1.55$/$-1.52$, confirming the value of balancing skewed groups. Removing \emph{fork entropy} costs $-1.36$/$-1.29$; collapsing the \emph{conditional length head} costs $-1.02$/$-0.95$; fixing $G{=}8$ costs $-1.28$/$-1.16$; and reverting to full-group centering drops $-0.42$/$-0.38$ at matched contrast yield, confirming Proposition~\ref{prop:unbiased}.

\subsection{Mechanism Analysis}
\label{sec:mechanism}

\begin{figure*}[t]
    \centering
    \includegraphics[width=0.97\textwidth]{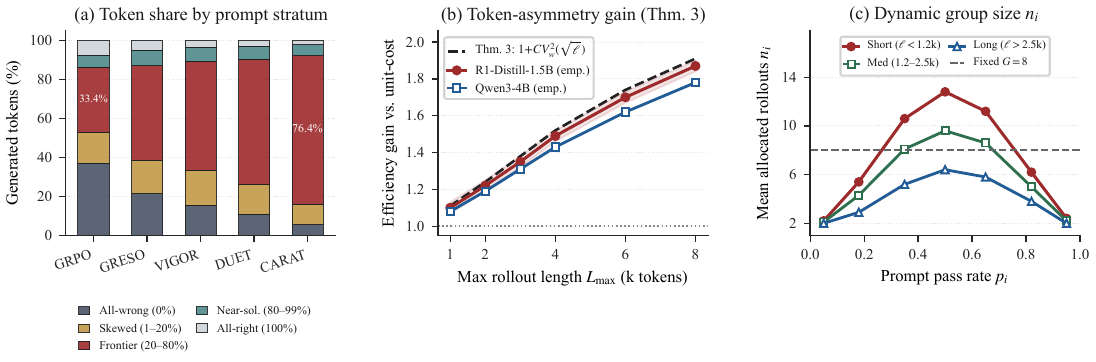}
    \caption{\textbf{How \method{} reallocates token compute.} \textbf{(a)} Generated token share by pass-rate stratum on R1-Distill-1.5B: \method{} cuts all-wrong waste from $37.2\%$ (GRPO) to $5.6\%$ and directs $76.4\%$ of tokens into the frontier. \textbf{(b)} Empirical efficiency gain over unit-cost allocation tracks Theorem~\ref{thm:asymmetry}'s $1{+}\CV_w^2(\sqrt{\ell})$ across $L_{\max}\in[1\text{K},8\text{K}]$. \textbf{(c)} Mean allocated group size $n_i$: short frontier prompts expand to $12.8$, long frontier prompts stay near $6.4$, and degenerate endpoints stop at $n_i\approx 2$.}
    \label{fig:mechanism}
\end{figure*}

\begin{figure*}[t]
    \centering
    \includegraphics[width=0.97\textwidth]{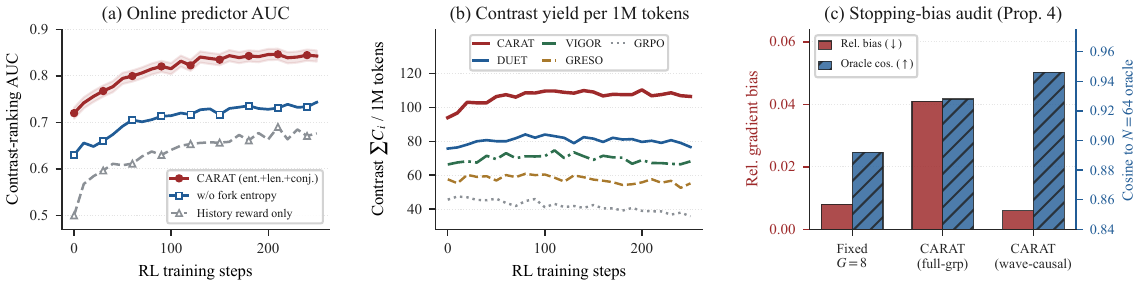}
    \caption{\textbf{Predictor calibration, contrast yield, and stopping bias.} \textbf{(a)} Contrast-ranking AUC: fork entropy and conjugate updates sustain $0.84$ AUC vs.\ $0.73$ without entropy. \textbf{(b)} Contrast per 1M tokens remains $2.4\times$ GRPO throughout training. \textbf{(c)} Against an $N{=}64$ oracle, full-group centering shows $4.1\%$ bias under adaptive stopping, while \method{}'s wave-causal baseline cuts bias to $0.6\%$ and raises oracle cosine to $0.946$ (Proposition~\ref{prop:unbiased}).}
    \label{fig:calibration}
\end{figure*}

\paragraph{Token reallocation and Theorem~\ref{thm:asymmetry} verification.}
Figure~\ref{fig:mechanism}(a) shows GRPO spends $37.2\%$ of tokens on unsolved all-wrong prompts and only $33.4\%$ on the $20\%$--$80\%$ frontier; \method{} cuts all-wrong spend to $5.6\%$ and channels $76.4\%$ into the frontier. In Figure~\ref{fig:mechanism}(b), \method{}'s empirical efficiency ratio over its unit-cost ablation ($\hat{\ell}_i{\equiv}1$) tracks Theorem~\ref{thm:asymmetry}'s $1{+}\CV_w^2(\sqrt{\ell})$ tightly across $L_{\max}\in[1\text{K},8\text{K}]$, climbing from $1.10\times$ to $1.87\times$. Figure~\ref{fig:mechanism}(c) confirms Theorem~\ref{thm:waterfill}'s $\hat{\ell}_i^{-1/2}$ profile: degenerate prompts stop at $n_i\approx 2$, while frontier prompts expand to $12.8$ (short), $9.6$ (medium), and $6.4$ (long).

\paragraph{Calibration and stopping-bias audit.}
Figure~\ref{fig:calibration}(a) shows fork entropy lifts cold-start AUC from $0.63$ to $0.72$ and steady-state AUC to $0.84$, sustaining $>105$ contrast/1M tokens across $250$ steps (Figure~\ref{fig:calibration}b). Auditing gradients against an $N{=}64$ oracle (Figure~\ref{fig:calibration}c), full-group centering exhibits $4.1\%$ relative norm bias under adaptive stopping, whereas \method{}'s wave-causal baseline cuts bias to $0.6\%$ (matching fixed $G{=}8$) while boosting oracle cosine similarity to $0.946$.

\subsection{Efficiency, Speedup, and Scaling}
\label{sec:efficiency}

\begin{figure*}[t]
    \centering
    \includegraphics[width=0.98\textwidth]{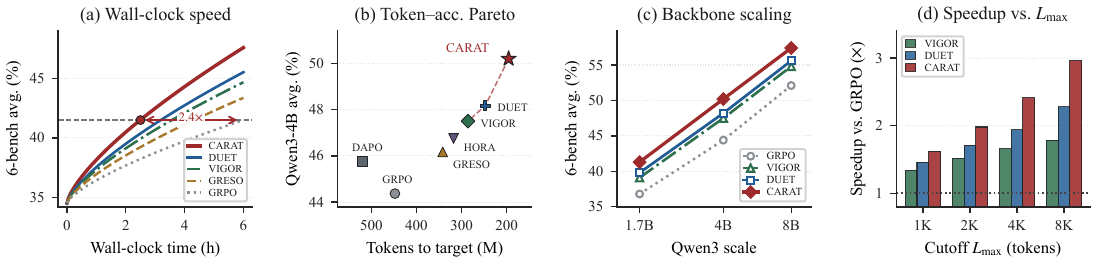}
    \caption{\textbf{Speedup, Pareto frontier, and scaling.} \textbf{(a)} Convergence vs.\ wall-clock hours on R1-Distill-1.5B ($4{\times}$H100): \method{} reaches GRPO's 6.0\,h accuracy in $2.49$\,h ($2.4\times$ faster). \textbf{(b)} Accuracy vs.\ generated tokens to target on Qwen3-4B-Base. \textbf{(c)} Qwen3 scaling (1.7B--8B): $+4.5$ to $+5.8$ gains over GRPO persist. \textbf{(d)} Speedup over GRPO grows with cutoff $L_{\max}$, reaching $2.96\times$ at $8\text{K}$.}
    \label{fig:results}
\end{figure*}

On R1-Distill-1.5B (Figure~\ref{fig:results}a), \method{} reaches GRPO's $6.0$\,h accuracy ($41.50\%$) in $2.49$\,h ($2.41\times$ speedup; $1.68\times$ faster than GRESO, $1.45\times$ faster than VIGOR, $1.24\times$ faster than DUET). On Qwen3-4B-Base (Figure~\ref{fig:results}b), \method{} dominates the accuracy--token Pareto frontier, cutting tokens to target by $56.3\%$ vs.\ GRPO and $31.5\%$ vs.\ VIGOR, with predictor/allocator overhead just $0.3$\,s/step ($0.4\%$, Appendix~\ref{app:profiling}). Gains persist across Qwen3-1.7B/4B/8B (Figure~\ref{fig:results}c), and speedup scales monotonically with $L_{\max}$ to $2.96\times$ at $8\text{K}$ (Figure~\ref{fig:results}d), matching Theorem~\ref{thm:asymmetry}.

\section{Conclusion}
\label{sec:conclusion}

We exposed two blind spots in GRPO rollout allocation---pricing rollouts uniformly despite $3\times$ outcome--length asymmetry, and treating usefulness as binary non-degeneracy rather than continuous contrast---and resolved both with \method{}, maximizing concave contrast-SNR utility per expected generated token. Backed by an exact Beta--Binomial contrast-gain law, KKT token-weighted water-filling, an exact token-asymmetry gain identity, and an unbiased wave-causal baseline, \method{} delivers large accuracy and $2.4\times$--$3.0\times$ wall-clock gains across backbones and reasoning lengths.

\section*{Limitations}

\method{} targets verifiable binary-reward RLVR settings ($r\in\{0,1\}$) where effective contrast $C(n,k)=k(n{-}k)/n$ has exact Beta--Binomial dynamics; extending our framework to continuous or rubric-based rewards~\citep{singh2026dense} requires replacing the Beta conjugate head with a Normal--Inverse-Gamma variance tracker while retaining the concave SNR utility and conditional length head. Second, multi-wave dispatch ($W{=}4$) introduces three lightweight synchronization barriers per RL step; although total allocator overhead is $<0.4\%$ of step time and vLLM prefix caching amortizes shared prompts across waves, ultra-high-throughput asynchronous RL pipelines with disaggregated workers would require streaming wave queues rather than synchronous step barriers. Third, because token-weighted allocation assigns fewer rollouts to extremely long prompts at fixed budget, problems whose only valid solutions require near-$L_{\max}$ derivations receive lower initial priority unless the floor threshold $\lambda_{\mathrm{floor}}$ preserves exploration (analyzed in Appendix~\ref{app:discussion}). Finally, our empirical evaluation spans models up to 8B parameters; verifying behavior on 32B--70B and MoE reasoning backbones remains future work.

\section*{Ethics Statement}

\method{} optimizes compute allocation during RL post-training on public mathematical, scientific, and coding benchmarks under their original licenses, without private user data or human-subject experiments. By cutting wasted rollout tokens by $40\%$--$56\%$ relative to uniform GRPO and oversampling baselines, \method{} reduces the energy footprint of training reasoning models. Because lower training cost can also make capability fine-tuning more accessible for misuse, standard safety evaluations remain essential before deployment.

\bibliography{custom}

\appendix
\raggedbottom
% ==========================================================================
% APPENDIX FOR CARAT
% ==========================================================================

\section{Extended Related Work and Taxonomy}
\label{app:related}

To situate \method{} precisely within the 2025--2026 RLVR efficiency literature, Table~\ref{tab:taxonomy} compares representative methods across six structural axes: whether they price compute in generated \emph{tokens} rather than unit rollouts, what \emph{utility objective} guides allocation, whether \emph{group sizes vary dynamically} per prompt, whether allocation adapts \emph{online within a step} from partial telemetry, whether the method avoids \emph{auxiliary LLM / external judge} models, and whether it accounts for \emph{optional-stopping bias}.

\begin{table*}[t]
\centering
\scriptsize
\setlength{\tabcolsep}{3.8pt}
\begin{tabular}{l c c c c c c}
\toprule
\textbf{Method} & \textbf{Cost metric} & \textbf{Utility signal} & \textbf{Dyn.\ $n_i$} & \textbf{Intra-step} & \textbf{No aux.\ LLM} & \textbf{Unbiased stop.} \\
\midrule
GRPO~\citep{shao2024deepseekmath} & uniform & none & \xmark & \xmark & \cmark & \cmark \\
DAPO (DS)~\citep{yu2025dapo} & oversample & binary non-deg. & \xmark & \xmark & \cmark & \cmark \\
GRESO~\citep{zheng2025greso} & unit rollout & binary non-deg. & \xmark & \xmark & \cmark & \cmark \\
Prompt Curriculum~\citep{gao2025curriculum} & unit rollout & predicted mean $r$ & \xmark & \xmark & \xmark & \cmark \\
DPS~\citep{mao2026dps} & unit rollout & HMM dynamics prior & \xmark & \xmark & \cmark & \cmark \\
GPS~\citep{qu2026gps} & unit rollout & gen.\ prompt predictor & \xmark & \xmark & \cmark & \cmark \\
POPO~\citep{mao2026popo} & unit rollout & off-policy group replay & \xmark & \xmark & \cmark & \cmark \\
Knapsack RL~\citep{li2025knapsack} & unit rollout & expected value knapsack & \cmark & \xmark & \cmark & \cmark \\
TRACE~\citep{zou2026trace} & unit rollout & root + prefix contrast & \cmark & \cmark & \cmark & \cmark \\
VIP~\citep{nguyen2026vip} & unit rollout & grad.\ variance & \cmark & \xmark & \cmark & \cmark \\
HORA~\citep{wang2026hora} & unit rollout & hit utility ($\ge 1$ right) & \cmark & \cmark & \cmark & \xmark \\
VIGOR~\citep{jiang2026vigor} & unit rollout & raw reward variance & \cmark & \cmark & \cmark & \xmark \\
CERO~\citep{zong2026cero} & unit rollout & horizon exposure & \xmark & \xmark & \cmark & \cmark \\
ARRoL~\citep{xu2026arrol} & partial tok. & partial-prefix head & \cmark & \cmark & \xmark & \xmark \\
DUET~\citep{hu2026duet} & tok.\ + abort & pre-rollout + marker gate & \cmark & \cmark & \cmark & \xmark \\
\rowcolor{oursbg}
\textbf{\method{} (ours)} & \textbf{cond.\ token} & \textbf{concave contrast SNR} & \cmark & \cmark & \cmark & \cmark \\
\bottomrule
\end{tabular}
\caption{\textbf{Structural comparison of RLVR rollout allocation methods.} \method{} is the only allocator that jointly models conditional outcome--length token cost, maximizes concave effective-contrast SNR over dynamic group sizes across waves without mid-generation truncation or auxiliary LLMs, and preserves unbiasedness via a wave-causal baseline.}
\label{tab:taxonomy}
\end{table*}

\paragraph{Relation to prompt-level curricula and replay.}
Online prompt-filtering methods---including GRESO~\citep{zheng2025greso}, online difficulty filtering~\citep{bae2026odf}, online difficulty prediction~\citep{qu2025difficulty}, difficulty-targeted replay~\citep{sun2025difficulty}, prompt curriculum learning~\citep{gao2025curriculum}, gradient-guided CurES~\citep{zeng2025cures}, dynamics-predictive sampling (DPS~\citep{mao2026dps}), generalizable predictive prompt selection (GPS~\citep{qu2026gps}), group-prioritized off-policy replay (POPO~\citep{mao2026popo}), prompt replay~\citep{baroian2026replay}, online-verified frontier tracking~\citep{wu2026movingedge}, unified reasoning selection~\citep{li2026unified}, graph-structured difficulty estimation~\citep{liu2026graphsched}, and latent explore--exploit sampling~\citep{liang2026leeps}---primarily select \emph{which} prompts or replayed groups enter a batch while retaining a fixed group size $G$ per selected prompt. When a prompt's pass rate is estimated from previous epochs alone, policy drift between visits causes stale rankings; conversely, relying on an external LLM evaluator adds substantial serving overhead. \method{} blends decayed historical telemetry with intra-step multi-wave updates from the active policy itself, requiring only a $32$-unit CPU MLP.

\paragraph{Relation to adaptive rollout allocators.}
Among variable-group allocators, GVM~\citep{yao2025gvm} and VIP~\citep{nguyen2026vip} minimize predicted gradient variance prior to sampling; Knapsack RL~\citep{li2025knapsack} allocates heterogeneous prompt budgets via knapsack optimization; HORA~\citep{wang2026hora} optimizes the probability of hitting at least one correct response across two phases (which favors hard prompts with $p_i\approx 0.1$ even when they yield severely skewed $(1,7)$ groups); XRPO~\citep{bamba2025xrpo} blends Student-$t$ uncertainty reduction with a UCB bonus and exemplar seeding; VIGOR~\citep{jiang2026vigor} iteratively expands prompts with high empirical variance under a fixed rollout count; CERO~\citep{zong2026cero} coordinates prompt admission over the training horizon via primal--dual pacing; FastRL~\citep{yang2026fastrl} scales rollout counts from historical advantage pruning;~\citet{fang2026allocate} and SERA~\citep{chen2026sera} combine dynamic rollout allocation with advantage or scale modulation; and TRACE~\citep{zou2026trace} and~\citet{tran2026measure} extend rollout budgeting to turn-level prefixes in multi-turn agentic RL. None of these account for the $2\times$--$3\times$ length asymmetry between failed and successful rollouts, nor do they normalize marginal concave contrast gain by conditional token cost.

\paragraph{Relation to token-level pruning and serving systems.}
DUET~\citep{hu2026duet} and ARRoL~\citep{xu2026arrol} attack token cost by aborting long or low-probability partial generations mid-flight, while TAILROLL~\citep{gholipour2026tailroll} addresses straggler tail latency at the inference-engine level and NAT~\citep{sang2026nat} reduces backward-pass token compute via Horvitz--Thompson token subsampling. \method{} is complementary to serving optimizations like TAILROLL and backward-pass subsampling like NAT, and avoids the distribution shift and missing-answer bias introduced by hard mid-generation truncation.

% ==========================================================================
\section{Complete Theoretical Proofs}
\label{app:proofs}

We provide self-contained proofs for Theorems~\ref{thm:marginal}--\ref{thm:asymmetry} and Proposition~\ref{prop:unbiased}. Throughout, for prompt $x_i$ we suppress the prompt index $i$ when unambiguous, writing $(n,k)$ for observed rollouts and successes, $\bar{r}=k/n$ (with the convention $n(\bar{r}-\hat{p})^2=0$ when $n{=}0$), and $(\alpha,\beta)$ for the current Beta posterior with $\nu=\alpha+\beta>0$ and $\hat{p}=\alpha/\nu$.

\subsection{Proof of Theorem~\ref{thm:marginal} (Exact Sequential Contrast-Gain Decomposition)}

\begin{lemma}[Beta--Binomial first two moments]
\label{lem:bb}
If $p\sim\Beta(\alpha,\beta)$ and $S\mid p \sim \mathrm{Binomial}(m,p)$, then with $\nu=\alpha+\beta$ and $\hat{p}=\alpha/\nu$,
\begin{equation}
\E[S] = m\hat{p}, \qquad \Var(S) = m\hat{p}(1{-}\hat{p})\frac{\nu + m}{\nu + 1}.
\end{equation}
\end{lemma}

\begin{proof}
By the law of total expectation, $\E[S]=\E[\E[S\mid p]]=m\E[p]=m\hat{p}$. By the law of total variance,
\begin{align}
\Var(S) &= \E[\Var(S\mid p)] + \Var(\E[S\mid p]) \nonumber\\
        &= m\,\E[p(1{-}p)] + m^2\,\Var(p).
\end{align}
For $p\sim\Beta(\alpha,\beta)$, $\Var(p)=\frac{\hat{p}(1-\hat{p})}{\nu+1}$ and $\E[p(1{-}p)]=\hat{p}(1{-}\hat{p})-\Var(p)=\frac{\nu}{\nu+1}\hat{p}(1{-}\hat{p})$. Substituting yields
\begin{align}
\Var(S) &= m\hat{p}(1{-}\hat{p})\frac{\nu}{\nu+1} + m^2\frac{\hat{p}(1{-}\hat{p})}{\nu+1} \nonumber\\
        &= m\hat{p}(1{-}\hat{p})\frac{\nu+m}{\nu+1}. \qedhere
\end{align}
\end{proof}

\begin{proof}[Proof of Theorem~\ref{thm:marginal}]
For any $n\ge 0$, $k\in\{0,\dots,n\}$, and $m\ge 1$, the post-wave effective contrast after observing $S$ new successes is
\begin{align}
C(n{+}m,k{+}S) &= \frac{(k{+}S)(n{+}m{-}k{-}S)}{n{+}m} \nonumber\\
&= k{+}S - \frac{(k{+}S)^2}{n{+}m}.
\end{align}
Taking expectation over $S\sim\BB(m,\alpha,\beta)$ and using $\E[(k{+}S)^2]=(k{+}\E[S])^2+\Var(S)$ together with Lemma~\ref{lem:bb}:
\begin{multline}
\E[C(n{+}m,k{+}S)] \\
= \frac{(k{+}m\hat{p})(n{+}m{-}k{-}m\hat{p}) - \Var(S)}{n{+}m}.
\end{multline}
First consider the cold-start case $n{=}0,k{=}0$ (where $C(0,0){=}0$):
\begin{align}
\Delta C(0,0,m) &= m\hat{p}(1{-}\hat{p}) - \hat{p}(1{-}\hat{p})\frac{\nu+m}{\nu+1} \nonumber\\
&= (m{-}1)\frac{\nu}{\nu+1}\hat{p}(1{-}\hat{p}),
\end{align}
matching Eq.~\eqref{eq:thm-contrast} since $m/(0{+}m){=}1$ and $n(\bar{r}{-}\hat{p})^2{=}0$.

Now consider $n\ge 1$ with $k=n\bar{r}$ and $C(n,k)=n\bar{r}(1{-}\bar{r})$. Expanding $D=(k{+}m\hat{p})(n{+}m{-}k{-}m\hat{p}) - (n{+}m)n\bar{r}(1{-}\bar{r})$:
\begin{align}
D &= n^2\bar{r}(1{-}\bar{r}) + nm\big[\bar{r}(1{-}\hat{p}) + \hat{p}(1{-}\bar{r})\big] \nonumber\\
&\quad + m^2\hat{p}(1{-}\hat{p}) - n^2\bar{r}(1{-}\bar{r}) - nm\bar{r}(1{-}\bar{r}) \nonumber\\
&= nm\big[\hat{p} - 2\bar{r}\hat{p} + \bar{r}^2\big] + m^2\hat{p}(1{-}\hat{p}) \nonumber\\
&= nm\big[\hat{p}(1{-}\hat{p}) + (\bar{r}{-}\hat{p})^2\big] + m^2\hat{p}(1{-}\hat{p}),
\end{align}
using the identity $\hat{p}-2\bar{r}\hat{p}+\bar{r}^2 = \hat{p}(1{-}\hat{p}) + (\bar{r}{-}\hat{p})^2$. Subtracting $\Var(S)=m\hat{p}(1{-}\hat{p})\frac{\nu+m}{\nu+1}$ and dividing by $n{+}m$ yields
\begin{align}
\Delta C(n,k,m) &= \frac{m}{n{+}m}\bigg[n(\bar{r}{-}\hat{p})^2 \nonumber\\
&\quad + \left(n + m - \frac{\nu+m}{\nu+1}\right)\hat{p}(1{-}\hat{p})\bigg] \nonumber\\
&= \frac{m}{n{+}m}\bigg[n(\bar{r}{-}\hat{p})^2 \nonumber\\
&\quad + \left(n + \frac{(m{-}1)\nu}{\nu+1}\right)\hat{p}(1{-}\hat{p})\bigg],
\end{align}
since $m - \frac{\nu+m}{\nu+1} = \frac{(m-1)\nu}{\nu+1}$. Setting $m{=}1$ immediately gives $\Delta C(n,k,1)=\frac{n}{n+1}[\hat{p}(1{-}\hat{p})+(\bar{r}{-}\hat{p})^2]$.
\end{proof}

\subsection{Proof of Theorem~\ref{thm:waterfill} (Token-Weighted Water-Filling Optimality)}

\begin{proof}
Define $f_i(n_i) = U((n_i{-}1)\tilde{v}_i) = 1 - \frac{\tau}{(n_i{-}1)\tilde{v}_i+\tau}$ on $n_i\in[1,G_{\max}]$, with $f_i(0)=0$. For $n_i\ge 1$,
\begin{align}
f_i'(n_i) &= \frac{\tau\tilde{v}_i}{\big((n_i{-}1)\tilde{v}_i+\tau\big)^2} > 0, \\
f_i''(n_i) &= -\frac{2\tau\tilde{v}_i^2}{\big((n_i{-}1)\tilde{v}_i+\tau\big)^3} < 0,
\end{align}
so each $f_i$ is strictly increasing and strictly concave on $[1,G_{\max}]$. Since $f_i(1)=0=f_i(0)$ while $1\cdot\hat{\ell}_i>0$, any allocation with $n_i^*=1$ is strictly dominated by $n_i^*=0$. Consider the concave relaxation on active prompts with Lagrangian $\mathcal{L}(\bm{n},\lambda,\bm{\mu},\bm{\gamma})$ given by
\begin{align}
\mathcal{L} &= \sum_{i=1}^M f_i(n_i) - \lambda\!\left(\sum_{i=1}^M n_i\hat{\ell}_i - B_{\mathrm{tok}}\right) \nonumber\\
&\quad + \sum_{i=1}^M \mu_i(n_i{-}1) - \sum_{i=1}^M \gamma_i(n_i{-}G_{\max}).
\end{align}
By Slater's condition and strict concavity on $[1,G_{\max}]$, the KKT conditions are necessary and sufficient for a unique optimum given $\lambda^*>0$. Interior stationarity $f_i'(n_i^*)/\hat{\ell}_i = \lambda^*$ gives
\begin{align}
(n_i^*{-}1)\tilde{v}_i + \tau &= \sqrt{\frac{\tau\tilde{v}_i}{\lambda^*\hat{\ell}_i}}, \\
n_i^* &= 1 + \sqrt{\frac{\tau}{\lambda^*\hat{\ell}_i\tilde{v}_i}} - \frac{\tau}{\tilde{v}_i}.
\end{align}
Notice $n_i^* > 1$ holds iff $\sqrt{\frac{\tau}{\lambda^*\hat{\ell}_i\tilde{v}_i}} > \frac{\tau}{\tilde{v}_i}$, i.e., $\frac{\tilde{v}_i}{\hat{\ell}_i} > \lambda^*\tau$. For prompts violating this condition, $f_i'(1)/\hat{\ell}_i = \tilde{v}_i/(\tau\hat{\ell}_i) \le \lambda^*$, so the optimum sets $n_i^*=0$. Clipping at $G_{\max}$ enforces the box constraint, establishing Eq.~\eqref{eq:waterfill}.

For the discrete guarantee, view each integer increment $n\to n{+}1$ ($n\ge 2$) as an item of weight $\hat{\ell}_i$ and value $g_{i,n}=f_i(n{+}1)-f_i(n)$, and the initial pair $0\to 2$ as an item of weight $2\hat{\ell}_i$ and value $f_i(2)$. Because $f_i$ is strictly concave on $[1,G_{\max}]$, densities $g_{i,n}/\hat{\ell}_i$ strictly decrease in $n\ge 2$, and Algorithm~\ref{alg:carat} selects the highest-density prefix $m_i^*$. By fractional knapsack duality for separable concave objectives, greedy dispatch by descending density matches the fractional upper bound up to at most the single straddling item crossing $B_{\mathrm{tok}}$, whose utility is at most $\max_i U(C_i(G_{\max}))$ and whose token share is at most $G_{\max}\ell_{\max}/B_{\mathrm{tok}}$.
\end{proof}

\subsection{Proof of Theorem~\ref{thm:asymmetry} (Exact Token-Asymmetry Efficiency Gain)}

\begin{proof}
Write $a_i = n_i\tilde{v}_i + \tau > 0$ for each active prompt $i\in\{1,\dots,M\}$. Total residual risk is $R(\bm{a})=\sum_{i=1}^M \frac{\tau}{a_i}$, and the token constraint $\sum_{i=1}^M n_i\hat{\ell}_i = B_{\mathrm{tok}}$ rewrites as
\begin{equation}
\sum_{i=1}^M a_i\,\frac{\hat{\ell}_i}{\tilde{v}_i} = B_{\mathrm{tok}} + \tau\sum_{i=1}^M\frac{\hat{\ell}_i}{\tilde{v}_i} \;\equiv\; \widetilde{B}.
\end{equation}
\textbf{Token-optimal risk $R_{\mathrm{tok}}^*$.} By Cauchy--Schwarz,
\begin{equation}
\left(\sum_{i=1}^M \frac{1}{a_i}\right)\!\left(\sum_{i=1}^M a_i\frac{\hat{\ell}_i}{\tilde{v}_i}\right) \;\ge\; \left(\sum_{i=1}^M \sqrt{\frac{\hat{\ell}_i}{\tilde{v}_i}}\right)^2,
\end{equation}
with equality attained uniquely at $a_i^{\mathrm{tok}} \propto \sqrt{\tilde{v}_i/\hat{\ell}_i}$. Hence
\begin{equation}
R_{\mathrm{tok}}^* = \frac{\tau}{\widetilde{B}}\left(\sum_{i=1}^M \sqrt{\frac{\hat{\ell}_i}{\tilde{v}_i}}\right)^2.
\end{equation}
\textbf{Unit-cost optimal risk $R_{\mathrm{unit}}^*$.} A unit-cost allocator solves the identical minimization with $\hat{\ell}_i\equiv 1$, yielding $a_i^{\mathrm{unit}} = c\,\sqrt{\tilde{v}_i}$. Rescaling $c$ to spend the exact same effective token budget $\widetilde{B}$ gives
\begin{equation}
c\sum_{i=1}^M \frac{\hat{\ell}_i}{\sqrt{\tilde{v}_i}} = \widetilde{B} \;\implies\; c = \frac{\widetilde{B}}{\sum_{i=1}^M \hat{\ell}_i/\sqrt{\tilde{v}_i}}.
\end{equation}
Substituting $a_i^{\mathrm{unit}}=c\sqrt{\tilde{v}_i}$ into $R(\bm{a})$ yields
\begin{equation}
R_{\mathrm{unit}}^* = \frac{\tau}{\widetilde{B}}\left(\sum_{i=1}^M \frac{\hat{\ell}_i}{\sqrt{\tilde{v}_i}}\right)\!\left(\sum_{i=1}^M \frac{1}{\sqrt{\tilde{v}_i}}\right).
\end{equation}
\textbf{Exact ratio.} Canceling $\tau/\widetilde{B}$ and defining weights $w_i = \frac{\tilde{v}_i^{-1/2}}{\sum_{j=1}^M \tilde{v}_j^{-1/2}}$ with $X=\sqrt{\hat{\ell}_i}$ under $w$:
\begin{align}
\frac{R_{\mathrm{unit}}^*}{R_{\mathrm{tok}}^*} &= \frac{\E_w[X^2]}{(\E_w[X])^2} = 1 + \frac{\Var_w(X)}{(\E_w[X])^2} \nonumber\\
&= 1 + \CV_w^2\!\big(\sqrt{\hat{\ell}}\big) \ge 1,
\end{align}
with equality iff $\Var_w(\sqrt{\hat{\ell}})=0$, i.e., all active prompts share identical expected length $\hat{\ell}_i$.
\end{proof}

\subsection{Proof of Proposition~\ref{prop:unbiased} (Wave-Causal Unbiasedness and Complexity)}

\begin{proof}
Let $\{\mathcal{F}_w\}_{w=0}^W$ be the filtration of all rollout telemetry up to wave $w$. By Algorithm~\ref{alg:carat}, the wave-$w$ allocation size $m_{i,w}\ge 0$ is $\mathcal{F}_{w-1}$-measurable, and $N_i=\sum_{w=1}^W m_{i,w}\le G_{\max}$ is bounded.

For any wave $w\ge 2$ and rollout $j\in\mathcal{W}_{i,w}$, the baseline $b_{i,w}^{\mathrm{causal}}=\bar{r}_{i,<w}$ is $\mathcal{F}_{w-1}$-measurable while $(y_{i,j},r_{i,j})$ is drawn freshly from $\pi_\theta(\cdot\mid x_i)$ independently of $\mathcal{F}_{w-1}$. Using $\E[s_{i,j}]=0$:
\begin{align}
&\E\!\left[(r_{i,j}{-}b_{i,w}^{\mathrm{causal}})s_{i,j} \,\middle|\, \mathcal{F}_{w-1}\right] \nonumber\\
&\quad = \E[r_{i,j}s_{i,j}] - b_{i,w}^{\mathrm{causal}}\E[s_{i,j}] = \nabla_\theta J(\pi_\theta;x_i).
\end{align}
For $w{=}1$, conditioned on $\mathcal{F}_0$-measurable $m_{i,1}\ge 2$, the wave-1 rollouts are i.i.d., so the leave-one-out baseline $b_{i,1,j}^{\mathrm{causal}}$ is independent of $(y_{i,j},s_{i,j})$, yielding the same conditional expectation $\nabla_\theta J(\pi_\theta;x_i)$. Summing over $w=1,\dots,W$ by the tower property:
\begin{align}
\E\!\left[\hat{g}_i^{\mathrm{causal}}\right]
&= \sum_{w=1}^W \E\!\left[\sum_{j\in\mathcal{W}_{i,w}}\nabla_\theta J(\pi_\theta;x_i)\right] \nonumber\\
&= \E[N_i]\,\nabla_\theta J(\pi_\theta;x_i).
\end{align}
By contrast, for full-group centering $\hat{g}_i^{\mathrm{full}}=\sum_{j=1}^{N_i}(r_{i,j}-\bar{r}_i)s_{i,j}$, Wald's identity gives $\E[\sum_{j=1}^{N_i} r_{i,j}s_{i,j}]=\E[N_i]\nabla_\theta J$, whereas the baseline term retains nonzero covariance
\begin{equation}
\E\!\left[\bar{r}_i\sum_{j=1}^{N_i} s_{i,j}\right] = \Cov\!\left(\bar{r}_i - p_i,\,\sum_{j=1}^{N_i} s_{i,j}\right).
\end{equation}
By Cauchy--Schwarz, dividing by $\E[N_i]$ gives relative bias bounded by $\mathcal{O}(\Var(N_i)/\E[N_i]^2)$ (vanishing when $N_i$ is deterministic).

For complexity, one forward pass of the $32$-unit MLP over $M$ prompts costs $\mathcal{O}(Md_f)$ ($d_f{=}18$), evaluating $\Delta U_i(m)$ for $m\le G_{\max}$ via cached log-gamma tables costs $\mathcal{O}(MG_{\max})$, and sorting costs $\mathcal{O}(M\log M)$. At $M{=}256, G_{\max}{=}16$, this requires $<5\times 10^4$ FLOPs/wave ($<1.2$\,ms on one CPU core).
\end{proof}

% ==========================================================================
\section{Detailed Experimental Setup and Predictor Details}
\label{app:setup}

\paragraph{Training and evaluation hyperparameters.}
Tables~\ref{tab:app-hparams} and~\ref{tab:app-rollout} list the policy optimization, rollout generation, evaluation, and \method{} hyperparameters shared across all models. All runs use PyTorch FSDP (ZeRO-3 for 7B/8B, ZeRO-2 for 1.5B--4B) in bf16 with vLLM v0.7 prefix-cached rollout engines on $4{\times}$ NVIDIA H100 80GB GPUs. Following DAPO~\citep{yu2025dapo} and Dr.GRPO~\citep{liu2025drgrpo}, we set $\beta_{\mathrm{KL}}{=}0$ and symmetric $\epsilon_{\mathrm{clip}}{=}0.2$ for GRPO/GRESO/HORA/VIGOR/DUET/\method{}, while DAPO (DS) uses clip-higher $(0.2, 0.28)$.

\begin{table}[ht]
\centering
\scriptsize
\setlength{\tabcolsep}{3.0pt}
\begin{tabular}{l l}
\toprule
\textbf{Hyperparameter} & \textbf{Value} \\
\midrule
Optimizer & AdamW, $(\beta_1,\beta_2)=(0.9,0.999)$ \\
Learning rate & $1{\times}10^{-6}$ (10-step warmup) \\
Weight decay / Grad clip & $0.01$ / $1.0$ \\
Prompt batch size $B$ & $128$ (also $256$ in App.~\ref{app:extra}) \\
Reference group size $G$ & $8$ (also $16$ in App.~\ref{app:extra}) \\
Clip $\epsilon_{\mathrm{clip}}$ / KL $\beta_{\mathrm{KL}}$ & $0.2$ / $0.0$ \\
Entropy bonus coeff. & $1{\times}10^{-3}$ \\
Random seeds & $3$ ($42, 1024, 2026$) \\
\bottomrule
\end{tabular}
\caption{\textbf{Policy-optimization hyperparameters} shared across all evaluated methods.}
\label{tab:app-hparams}
\end{table}

\begin{table}[ht]
\centering
\scriptsize
\setlength{\tabcolsep}{2.8pt}
\begin{tabular}{l l}
\toprule
\textbf{Parameter} & \textbf{Value} \\
\midrule
Max prompt length & $1{,}024$ tokens \\
Default max rollout $L_{\max}$ & $4{,}096$ (swept $1\text{K}$--$8\text{K}$) \\
Train sampling & $T{=}1.0$, top-$p{=}1.0$ \\
Eval (AIME24/25, AMC23) & $T{=}0.6$, top-$p{=}0.95$, avg@16 \\
Eval (MATH500, Min., Oly.) & $T{=}0.6$, top-$p{=}0.95$, avg@4 \\
\midrule
\method{} waves $W$ / pool $M$ & $4$ / $2B{=}256$ \\
\method{} max group $G_{\max}$ / $\tau$ & $16$ / $1.2$ \\
\method{} length weight $\gamma_\ell$ & $2.0$ \\
\method{} density floor $\lambda_{\mathrm{floor}}$ & $0.15\,\mathrm{median}(\rho)$ \\
\method{} history window $H_{\mathrm{win}}$ & $5$ visits (decay $0.7$) \\
\bottomrule
\end{tabular}
\caption{\textbf{Rollout generation, evaluation, and \method{} hyperparameters.}}
\label{tab:app-rollout}
\end{table}

\paragraph{Dual-head conjugate predictor architecture and training.}
The feature vector $\bm{z}_i\in\R^{18}$ concatenates:
\begin{itemize}[leftmargin=*,itemsep=1pt,topsep=2pt]
\item \emph{Current-step telemetry ($8$ dims)}: empirical pass rate $\bar{r}_i$, $\log(1{+}n_i)$, mean and std of top-$20\%$ fork entropy $\bar{H}_i^{\mathrm{top}\text{-}20\%}$, overall mean entropy $\bar{H}_i^{\mathrm{mean}}$, $\log(1{+}\bar{\ell}_i)$, truncation rate $\bar{\iota}_i$, and current-availability indicator $\Ind[n_i>0]$.
\item \emph{Decayed historical telemetry ($8$ dims)}: exponentially weighted (decay $0.7$, $H_{\mathrm{win}}{=}5$) historical pass rate, log cumulative visits, historical mean fork entropy, historical log success length, historical log failure length, historical truncation rate, $\log(1{+}\Delta t_i)$ steps since last visit, and history-availability indicator.
\item \emph{Prompt surface features ($2$ dims)}: log prompt token length and normalized training progress $t/T_{\max}$.
\end{itemize}
Features are standardized online via running window statistics. The network $\phi$ has two linear layers ($18{\to}32{\to}32$) with SiLU and LayerNorm, branching into the outcome head $(\ell_{\mu,i},\ell_{\nu,i})$ ($\nu_{\min}{=}1.0$) and conditional length head $(\log\tilde{\ell}_i^{(1)},\log\tilde{\ell}_i^{(0)})$.

For online supervision without leakage, every prompt $i$ with $n_i\ge 3$ over the past $5$ steps contributes prefix--suffix pairs at depths $d\in\{0,\dots,n_i{-}2\}$ weighted by $w_{i,d}=1/(n_i{-}1)$:
\begin{align}
\mathcal{L}_\phi(\psi) &= -\sum_{i,d} w_{i,d}\log P_{\BB}(s_{i,d}\mid m_{i,d},\alpha_{i,d},\beta_{i,d}) \nonumber\\
&\quad + \eta_\ell \sum_{i,j}\mathrm{Huber}\!\big(\log\tilde{\ell}_i^{(r_{i,j})}{-}\log\ell_{i,j}\big) \nonumber\\
&\quad + \lambda_\psi\|\psi\|_2^2,
\label{eq:pred-loss}
\end{align}
with $\eta_\ell{=}0.5$, $\lambda_\psi{=}10^{-3}$. We refit $\phi$ warm-started on CPU after every RL step using L-BFGS (max $35$ iterations, strong Wolfe line search), taking $32$--$44$\,ms/step.

\paragraph{Baseline implementation details.}
All baselines share the identical FSDP/vLLM stack, symbolic verifier, and evaluation harness:
\begin{itemize}[leftmargin=*,itemsep=1pt,topsep=2pt]
\item \textbf{DAPO (DS)}~\citep{yu2025dapo}: draws $G{=}8$ groups until $B{=}128$ non-degenerate groups are collected, with token-level loss averaging and clip-higher $(0.2,0.28)$.
\item \textbf{GRESO}~\citep{zheng2025greso}: tracks historical rewards with dynamic easy/hard skipping thresholds to filter degenerate prompts prior to generating $G{=}8$ rollouts.
\item \textbf{HORA}~\citep{wang2026hora}: draws a Phase-A probe of $G_0{=}2$ rollouts and allocates the remaining budget in Phase~B to maximize posterior hit utility under a uniform $\Beta(1,1)$ prior.
\item \textbf{VIGOR}~\citep{jiang2026vigor}: probes $2$ rollouts/prompt and expands prompts with highest empirical reward variance across $4$ rounds until the matched rollout budget is reached.
\item \textbf{DUET}~\citep{hu2026duet}: pairs a pre-rollout informativeness surrogate for rollout counts with adaptive length-abort and post-answer marker gates with importance reweighting under the matched step token budget.
\end{itemize}

% ==========================================================================
\section{Additional Benchmarks, Transfer, and Batch Configurations}
\label{app:extra}

\paragraph{Out-of-domain transfer to science and executable code.}
Table~\ref{tab:ood} evaluates the math-trained \textsc{Qwen3-4B-Base} and \textsc{Qwen2.5-Math-7B} checkpoints from Table~\ref{tab:main} zero-shot on graduate science (\textsc{GPQA-Diamond}~\citep{rein2023gpqa}) and competitive code generation (\textsc{LiveCodeBench} v5~\citep{jain2024livecodebench}). \method{} retains $+2.2$ to $+3.4$ points over GRPO and $+0.9$ to $+1.3$ over DUET, confirming that balanced frontier contrast improves general analytical reasoning.

\begin{table}[ht]
\centering
\footnotesize
\setlength{\tabcolsep}{3.6pt}
\begin{tabular}{l cc cc}
\toprule
& \multicolumn{2}{c}{\textbf{Qwen3-4B-Base}} & \multicolumn{2}{c}{\textbf{Qwen2.5-Math-7B}} \\
\cmidrule(lr){2-3}\cmidrule(lr){4-5}
\textbf{Method} & \textbf{GPQA-D} & \textbf{LCB v5} & \textbf{GPQA-D} & \textbf{LCB v5} \\
\midrule
GRPO       & 39.4 & 24.8 & 36.9 & 22.1 \\
DAPO (DS)  & 40.2 & 25.5 & 37.6 & 22.8 \\
GRESO      & 40.5 & 25.8 & 37.9 & 23.0 \\
HORA       & 40.8 & 26.0 & 38.2 & 23.4 \\
VIGOR      & 41.2 & 26.4 & 38.6 & 23.8 \\
DUET       & 41.5 & 26.7 & 39.1 & 24.1 \\
\rowcolor{oursbg}
\textbf{\method{}} & \textbf{42.8} & \textbf{27.6} & \textbf{40.0} & \textbf{25.0} \\
\bottomrule
\end{tabular}
\caption{\textbf{Out-of-domain zero-shot transfer} on GPQA-Diamond (acc., \%) and LiveCodeBench v5 (pass@1, \%) using math-trained checkpoints from Table~\ref{tab:main}.}
\label{tab:ood}
\end{table}

\paragraph{Large-batch ($B{=}256$) and $G{=}16$ configurations.}
Table~\ref{tab:large-cfg} reports convergence at $(B{=}256, G{=}8)$ and $(B{=}128, G{=}16)$ at matched $600\text{M}$-token budgets ($G_{\max}{=}24$ for \method{} at $G{=}16$). \method{}'s advantage over unit-cost allocators widens at $G{=}16$ ($+2.45$ over VIGOR on Qwen3-4B) because larger nominal groups amplify wasted rollouts on already-saturated or degenerate prompts.

\begin{table}[ht]
\centering
\footnotesize
\setlength{\tabcolsep}{3.2pt}
\begin{tabular}{l cc cc}
\toprule
& \multicolumn{2}{c}{\textbf{$B{=}256, G{=}8$}} & \multicolumn{2}{c}{\textbf{$B{=}128, G{=}16$}} \\
\cmidrule(lr){2-3}\cmidrule(lr){4-5}
\textbf{Method} & \textbf{Q2.5-1.5B} & \textbf{Q3-4B} & \textbf{Q2.5-1.5B} & \textbf{Q3-4B} \\
\midrule
GRPO       & 36.85 & 46.90 & 37.40 & 47.65 \\
DAPO (DS)  & 38.10 & 48.05 & 38.55 & 48.80 \\
GRESO      & 38.45 & 48.42 & 38.95 & 49.15 \\
VIGOR      & 39.20 & 49.35 & 39.80 & 50.10 \\
DUET       & 39.85 & 50.08 & 40.55 & 50.95 \\
\rowcolor{oursbg}
\textbf{\method{}} & \textbf{41.32} & \textbf{51.85} & \textbf{42.18} & \textbf{52.55} \\
\bottomrule
\end{tabular}
\caption{\textbf{Large-batch ($B{=}256$) and large-group ($G{=}16$) evaluation} at matched $600\text{M}$-token budget (6-benchmark avg., \%).}
\label{tab:large-cfg}
\end{table}

% ==========================================================================
\section{Multi-Seed Stability, Scaling, and Sensitivity}
\label{app:sens}

\begin{figure*}[t]
    \centering
    \includegraphics[width=0.98\textwidth]{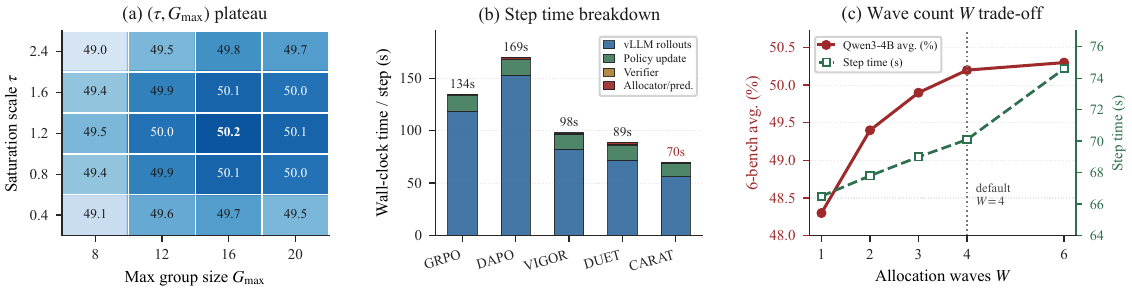}
    \caption{\textbf{Hyperparameter sensitivity, step-time profiling, and wave-count trade-off.} \textbf{(a)} Smooth accuracy plateau across saturation scale $\tau\in[0.8,2.4]$ and max group size $G_{\max}\in[12,20]$ on Qwen3-4B-Base. \textbf{(b)} Per-step wall-clock breakdown on $4{\times}$H100: \method{} cuts step time from $134$\,s (GRPO) to $70$\,s while spending only $0.3$\,s ($0.4\%$) in the predictor and allocator. \textbf{(c)} Wave count $W$: accuracy saturates by $W{=}4$ while keeping vLLM batching overhead low.}
    \label{fig:app-diag}
\end{figure*}

\paragraph{Multi-seed stability.}
Table~\ref{tab:seeds} reports 3-seed means and standard deviations across all four main backbones; \method{}'s margin over DUET exceeds $6\times$ the cross-seed std on every model.

\begin{table}[ht]
\centering
\scriptsize
\setlength{\tabcolsep}{2.2pt}
\begin{tabular}{l cccc}
\toprule
\textbf{Method} & \textbf{Q2.5-1.5B} & \textbf{R1-1.5B} & \textbf{Q3-4B} & \textbf{Q2.5-7B} \\
\midrule
GRPO  & $34.20{\pm}.24$ & $41.50{\pm}.29$ & $44.37{\pm}.22$ & $44.85{\pm}.25$ \\
GRESO & $35.93{\pm}.26$ & $43.37{\pm}.31$ & $46.17{\pm}.24$ & $46.62{\pm}.27$ \\
VIGOR & $37.00{\pm}.22$ & $44.68{\pm}.25$ & $47.50{\pm}.21$ & $47.97{\pm}.23$ \\
DUET  & $37.62{\pm}.25$ & $45.53{\pm}.27$ & $48.17{\pm}.22$ & $48.60{\pm}.24$ \\
\rowcolor{oursbg}
\textbf{\method{}} & $\mathbf{39.20{\pm}.19}$ & $\mathbf{47.60{\pm}.21}$ & $\mathbf{50.20{\pm}.18}$ & $\mathbf{50.62{\pm}.20}$ \\
\bottomrule
\end{tabular}
\caption{\textbf{Multi-seed stability} (mean $\pm$ std over 3 seeds, 6-benchmark avg., \%).}
\label{tab:seeds}
\end{table}

\paragraph{Backbone scaling.}
Table~\ref{tab:scaling} details the Qwen3 scaling ladder (`1.7B`, `4B`, `8B`) from Figure~\ref{fig:results}(c). Across a $4.7\times$ jump in scale, \method{} retains $+4.5$ to $+5.8$ points over GRPO while cutting tokens to target accuracy by $56.1\%$ on average.

\begin{table}[ht]
\centering
\scriptsize
\setlength{\tabcolsep}{3.0pt}
\begin{tabular}{l ccc c}
\toprule
\textbf{Method} & \textbf{Q3-1.7B} & \textbf{Q3-4B} & \textbf{Q3-8B} & \textbf{Tok.\ Cut} \\
\midrule
GRPO  & 36.82 & 44.37 & 52.10 & --- \\
VIGOR & 39.14 & 47.50 & 54.82 & $35.4\%$ \\
DUET  & 39.81 & 48.17 & 55.64 & $44.2\%$ \\
\rowcolor{oursbg}
\textbf{\method{}} & \textbf{41.34} & \textbf{50.20} & \textbf{57.42} & $\mathbf{56.1\%}$ \\
\bottomrule
\end{tabular}
\caption{\textbf{Scaling across Qwen3 backbones} (6-benchmark avg., \% at matched wall-clock budget) and average token reduction to GRPO's final accuracy.}
\label{tab:scaling}
\end{table}

\paragraph{Hyperparameter sensitivity.}
Figure~\ref{fig:app-diag}(a,c) examines $(\tau, G_{\max})$ and wave count $W$ on \textsc{Qwen3-4B-Base}. Accuracy stays within $0.3$ points of $50.2\%$ across $\tau\in[0.8,1.6]$ and $G_{\max}\in[12,20]$. Very small $\tau{=}0.4$ saturates groups too early ($49.7\%$), whereas $\tau{=}2.4$ approaches linear contrast ($49.8\%$). Increasing waves from $W{=}1$ ($48.3\%$) to $W{=}4$ ($50.2\%$) adds $+1.9$ points for only $3.6$\,s/step; $W{=}6$ adds $+0.1$ points at $+4.5$\,s extra latency.

% ==========================================================================
\section{Step-Time Profiling and Predictor Diagnostics}
\label{app:profiling}

Table~\ref{tab:profiling} details per-step wall-clock profiling on \textsc{Qwen3-4B-Base} ($4{\times}$H100, $B{=}128, L_{\max}{=}4{,}096$), matching Figure~\ref{fig:app-diag}(b). Despite $4$ waves, \method{} cuts per-step wall-clock time from $134.4$\,s (GRPO) to $70.1$\,s ($1.92\times$ faster/step), spending just $1.1$\,ms/wave on prediction/sorting and $38$\,ms/step on L-BFGS refitting ($0.3$\,s/step including telemetry collation, $0.4\%$ of total time).

\begin{table}[ht]
\centering
\scriptsize
\setlength{\tabcolsep}{2.8pt}
\begin{tabular}{l ccccc}
\toprule
\textbf{Method} & \textbf{Rollout} & \textbf{Update} & \textbf{Verif.} & \textbf{Alloc.} & \textbf{Total (s)} \\
\midrule
GRPO      & 118.4 & 14.8 & 1.2 & 0.0 & 134.4 \\
DAPO (DS) & 152.6 & 15.1 & 1.6 & 0.1 & 169.4 \\
VIGOR     &  82.4 & 14.2 & 1.1 & 0.4 &  98.1 \\
DUET      &  71.8 & 13.8 & 1.3 & 2.1 &  89.0 \\
\rowcolor{oursbg}
\textbf{\method{}} & \textbf{56.2} & \textbf{12.6} & \textbf{1.0} & \textbf{0.3} & \textbf{70.1} \\
\bottomrule
\end{tabular}
\caption{\textbf{Per-step wall-clock breakdown (s)} on Qwen3-4B-Base ($4{\times}$H100, $L_{\max}{=}4{,}096$).}
\label{tab:profiling}
\end{table}

Table~\ref{tab:pred-diag} evaluates dual-head predictor calibration over steps 50--250 on \textsc{DeepSeek-R1-Distill-Qwen-1.5B}: conditional length prediction cuts log-length MAE by $41\%$ over pooled length, and fork entropy + conjugate updating reduce outcome Brier score from $0.194$ to $0.128$.

\begin{table}[ht]
\centering
\scriptsize
\setlength{\tabcolsep}{3.0pt}
\begin{tabular}{l ccc}
\toprule
\textbf{Predictor variant} & \textbf{AUC ($\uparrow$)} & \textbf{Brier ($\downarrow$)} & \textbf{Len.\ MAE ($\downarrow$)} \\
\midrule
History reward only             & 0.672 & 0.194 & 0.542 \\
Reward + length (no entropy)    & 0.734 & 0.161 & 0.368 \\
Full features, pooled length    & 0.812 & 0.139 & 0.425 \\
Full features, non-conjugate    & 0.824 & 0.136 & 0.259 \\
\rowcolor{oursbg}
\textbf{\method{} dual-head conj.} & \textbf{0.844} & \textbf{0.128} & \textbf{0.248} \\
\bottomrule
\end{tabular}
\caption{\textbf{Online predictor calibration} (steps 50--250, R1-Distill-1.5B; Len.\ MAE in $\log$-token units).}
\label{tab:pred-diag}
\end{table}

% ==========================================================================
\section{Qualitative Wave-by-Wave Allocation Case Studies}
\label{app:cases}

Table~\ref{tab:cases} contrasts wave-by-wave allocation on four representative \textsc{DAPO-Math-17K} prompt archetypes during step~80 of \textsc{DeepSeek-R1-Distill-Qwen-1.5B} ($L_{\max}{=}4{,}096$).

\begin{table*}[t]
\centering
\scriptsize
\setlength{\tabcolsep}{3.8pt}
\begin{tabular}{l c c c c c}
\toprule
\textbf{Prompt archetype} & \textbf{True $p_i$/$\ell_i$} & \textbf{GRPO ($n_i$, tok, $C_i$)} & \textbf{VIGOR ($n_i$, tok, $C_i$)} & \textbf{\method{} waves $(m_1..m_4)$} & \textbf{\method{} ($n_i$, tok, $C_i$)} \\
\midrule
\textbf{A.} Unsolved Olympiad proof & $0.03$/$3.82\text{k}$ & $8$, $30.6\text{k}$, $0.00$ & $4$, $15.3\text{k}$, $0.00$ & $(2,0,0,0)$ [abandon] & $2$, $7.6\text{k}$, $0.00$ \\
\textbf{B.} Confident easy algebra & $0.96$/$0.91\text{k}$ & $8$, $7.3\text{k}$, $0.00$ & $2$, $1.8\text{k}$, $0.00$ & $(2,0,0,0)$ [abandon] & $2$, $1.8\text{k}$, $0.00$ \\
\textbf{C.} Hard long frontier & $0.35$/$2.95\text{k}$ & $8$, $23.6\text{k}$, $1.75$ & $12$, $35.4\text{k}$, $2.67$ & $(2,2,2,0)$ [saturate] & $6$, $17.7\text{k}$, $1.50$ \\
\textbf{D.} Crisp medium frontier & $0.52$/$1.18\text{k}$ & $8$, $9.4\text{k}$, $2.00$ & $8$, $9.4\text{k}$, $2.00$ & $(2,4,4,2)$ [expand] & $12$, $14.2\text{k}$, $3.00$ \\
\midrule
\textbf{Total (4 prompts)} & --- & $32$, $70.9\text{k}$, $3.75$ & $26$, $61.9\text{k}$, $4.67$ & --- & $22$, $\mathbf{41.3\text{k}}$, $\mathbf{4.50}$ \\
\bottomrule
\end{tabular}
\caption{\textbf{Representative wave-by-wave allocation traces} on four prompt archetypes (R1-Distill-1.5B, step~80). \method{} harvests $1.20\times$ GRPO's contrast with $41.7\%$ fewer tokens ($109.0$ vs.\ $52.9$ contrast/1M tok), avoiding VIGOR's $35.4\text{k}$-token over-investment in Archetype~C.}
\label{tab:cases}
\end{table*}

On Archetype~A (unsolved Olympiad proof hitting $3{,}820$ tokens/rollout with low fork entropy on repetitive dead-end loops), \method{} abandons after Wave~1 ($n_i{=}2$), saving $23.0\text{k}$ zero-gradient tokens vs.\ GRPO. On Archetype~C (long frontier problem at $2{,}950$ tokens), VIGOR pours $12$ rollouts ($35.4\text{k}$ tokens) because it ignores length; \method{} saturates at $6$ rollouts ($17.7\text{k}$ tokens, $C_i{=}1.50$) and reallocates saved tokens to expand Archetype~D to $12$ crisp rollouts ($C_i{=}3.00$) for $14.2\text{k}$ tokens.

% ==========================================================================
\section{Extended Discussion and Failure Modes}
\label{app:discussion}

\paragraph{When does token normalization matter most?}
Theorem~\ref{thm:asymmetry} ties the exact gain of token-weighted over unit-cost allocation to $\CV_w^2(\sqrt{\hat{\ell}})$. In short-answer or tightly length-capped tasks ($L_{\max}{=}512$), $\CV_w^2(\sqrt{\hat{\ell}})\to 0$ and \method{} reduces smoothly to a concave contrast-SNR allocator---still retaining continuous contrast and dynamic saturation gains over binary filtering. In long-CoT reasoning ($L_{\max}\in[4\text{K},16\text{K}]$), failed traces loop until truncation while correct traces terminate cleanly, pushing $\CV_w^2(\sqrt{\hat{\ell}})$ above $0.5$--$0.9$ and driving $2.4\times$--$3.0\times$ speedups.

\paragraph{Preventing hard-prompt starvation.}
Pricing prompts by token cost raises a natural question: could hard problems requiring long proofs be starved? Three safeguards prevent starvation: (i) KKT allocation scales gently as $\hat{\ell}_i^{-1/2}$ rather than $\hat{\ell}_i^{-1}$ (Theorem~\ref{thm:waterfill}), compressing a $3\times$ length gap into a $1.73\times$ group-size ratio; (ii) per-prompt normalization weights every kept non-degenerate prompt equally ($1/|\mathcal{B}_{\mathrm{eff}}|$) regardless of $n_i$; and (iii) the floor $\lambda_{\mathrm{floor}}$ re-admits prompts as the evolving policy brings them into the frontier. Table~\ref{tab:main} confirms \method{} achieves its largest relative gains on the hardest benchmarks (\textsc{AIME24}, \textsc{AIME25}, \textsc{OlympiadBench}).

\paragraph{Composability with serving and token-update accelerators.}
Because \method{} modifies only multi-wave dispatch and group baselines without truncating trajectories or dropping update tokens, it composes cleanly with straggler-aware serving (TAILROLL~\citep{gholipour2026tailroll}) and partial-token backpropagation (NAT~\citep{sang2026nat}).

\paragraph{Failure modes and practical diagnostics.}
During the initial $5$--$10$ steps of a cold-start base model lacking output-format adherence, nearly all responses fail formatting ($r_{i,j}{=}0$), leaving $\hat{\ell}_i^{(1)}$ uncalibrated; running $5$ uniform warm-up steps before enabling pruning prevents premature abandonment. For mislabeled or unsolvable short-answer prompts that transiently display moderate fork entropy, analytical conjugate updating~\eqref{eq:conjugate} drives $\hat{p}_i\to 0$ automatically over repeated zero-reward visits.

\end{document}